\documentclass[10pt,twocolumn,letterpaper]{article}

\usepackage[pagenumbers]{cvpr}     % arXiv: named authors, no ruler, page numbers

\usepackage[T1]{fontenc}   % a reference name uses \k (ogonek), which OT1 lacks
\usepackage{booktabs}
\usepackage{multirow}
\usepackage{arydshln}
\usepackage{amsmath,amssymb}
\usepackage{xspace}
\newcommand{\dash}{DASH\xspace}

\definecolor{cvprblue}{rgb}{0.21,0.49,0.74}
\usepackage[breaklinks,colorlinks,allcolors=cvprblue]{hyperref}

\def\confName{CVPR}
\def\confYear{2027}

\title{Compact CSG Abstraction of 3D Shapes with \\Differentiable Half-Space Primitives}

\author{
Jiyeop Kim$^{*}$\quad Byeonggyeol Choi$^{*}$\quad Jongwoo Lim$^{\dagger}$\\
Seoul National University\\
{\tt\footnotesize \{99edward, skymap33, jongwoo.lim\}@snu.ac.kr}
\vspace{-0.35cm}
}

\begin{document}
\twocolumn[{%
\renewcommand\twocolumn[1][]{#1}%
\maketitle

\begin{center}
    \centering
    \includegraphics[width=\linewidth]{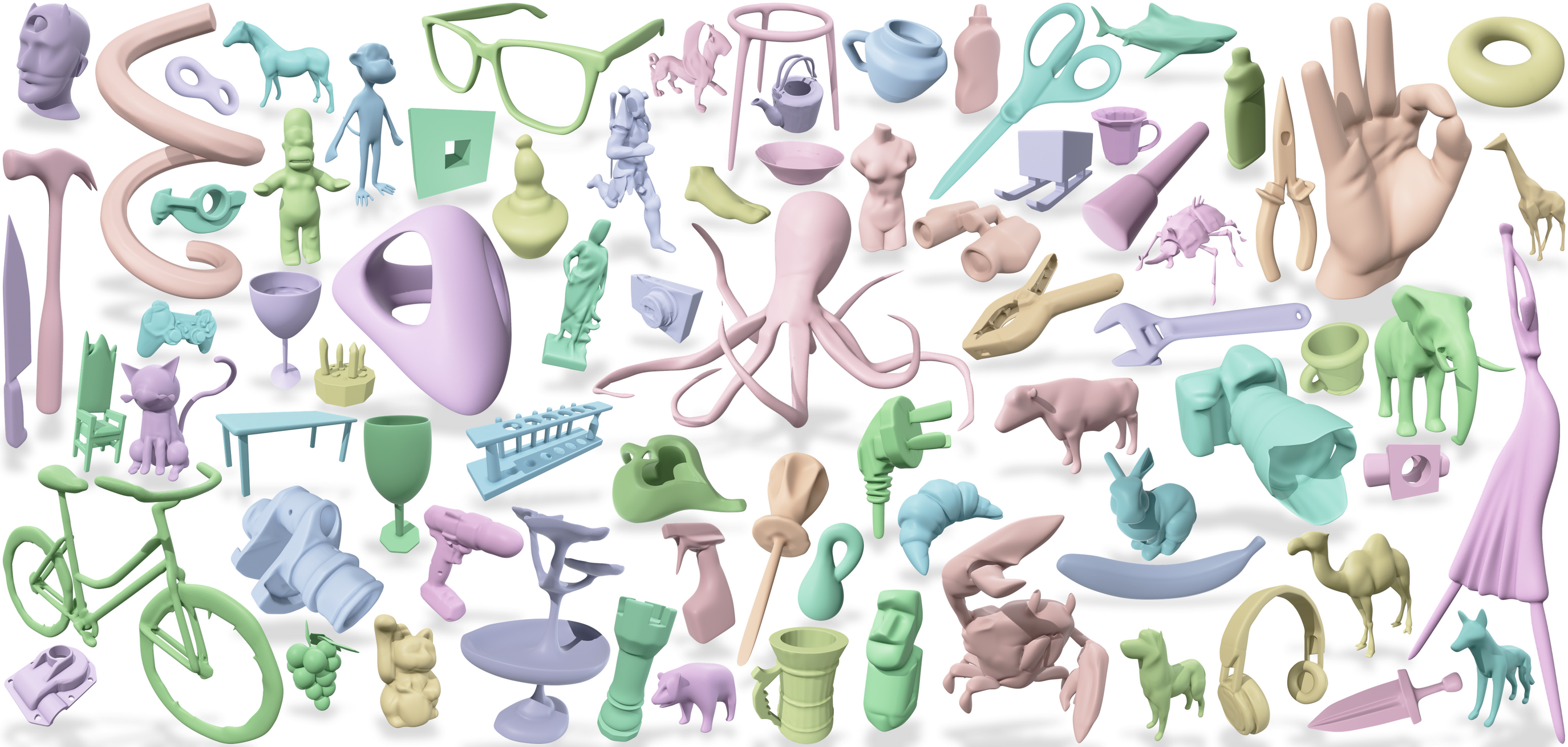}
    \captionof{figure}{Shapes reconstructed by \dash. Each shape is represented as a CSG tree whose leaves are smooth convex bodies formed by intersecting half-spaces. The meshes are extracted from the \dash SDF by occupancy-based dual contouring~\cite{hwang2024odc}.}
    \label{fig:teaser}
\end{center}%
}]

\begingroup
\renewcommand\thefootnote{}%
\footnotetext{* Equal contribution.}
\footnotetext{$\dagger$ Corresponding author.}
\footnotetext{Project page: \url{https://bigmacchoi.github.io/dash/}}
\endgroup

\begin{abstract}
Shape abstraction methods face a trade-off between compactness and accuracy.
Primitive-based abstraction methods use a few hundred parameters, but their accuracy is limited by the expressiveness of each primitive.
Convex decomposition methods achieve high accuracy but require tens of thousands of parameters because concave regions must be approximated by many convex pieces.
Moreover, both families represent a shape as a union of primitives or convex pieces, which limits their structural expressiveness.
To overcome these limitations, we present \dash (Differentiable Assembly of Smooth Half-spaces), a Constructive Solid Geometry (CSG) representation that combines convex bodies of learnable half-spaces with smooth Boolean operators.
Unlike conventional parametric primitives, each convex body is not restricted to a fixed number of parameters, and concave regions are represented by subtracting a few convex bodies.
The resulting tree defines a single closed-form signed distance field (SDF) and can therefore be fitted to a target shape by gradient-based optimization.
We initialize the tree by convex decomposition--based Alternating Sum of Volumes (CD-ASV), which recursively decomposes the target shape into convex bodies combined by alternating difference and union operations.
After fitting, a coarse-to-fine pruning procedure removes redundant hyperplanes through a differentiable parsimony loss, greedy removal, and shared-hyperplane factorization.
On four benchmarks, our method achieves the highest accuracy among the compared methods, with a parameter count of the same order of magnitude as that of primitive-based abstraction methods.
\end{abstract}

\vspace{-1cm}
\section{Introduction}
\label{sec:intro}

Many tasks in vision, graphics, and robotics rely on a compact and structured description of an object's shape.
Physics engines represent colliding objects by convex pieces, and grasp planners query signed distances and contact normals~\cite{turpin2022graspd}.
In such tasks the description must be accurate, because geometric errors directly change contact locations and the resulting physical behavior.
Existing shape abstraction methods, however, achieve either compactness or accuracy but not both.

\suppressfloats[t]
\begin{figure}[t]
\centering
\includegraphics[width=\linewidth]{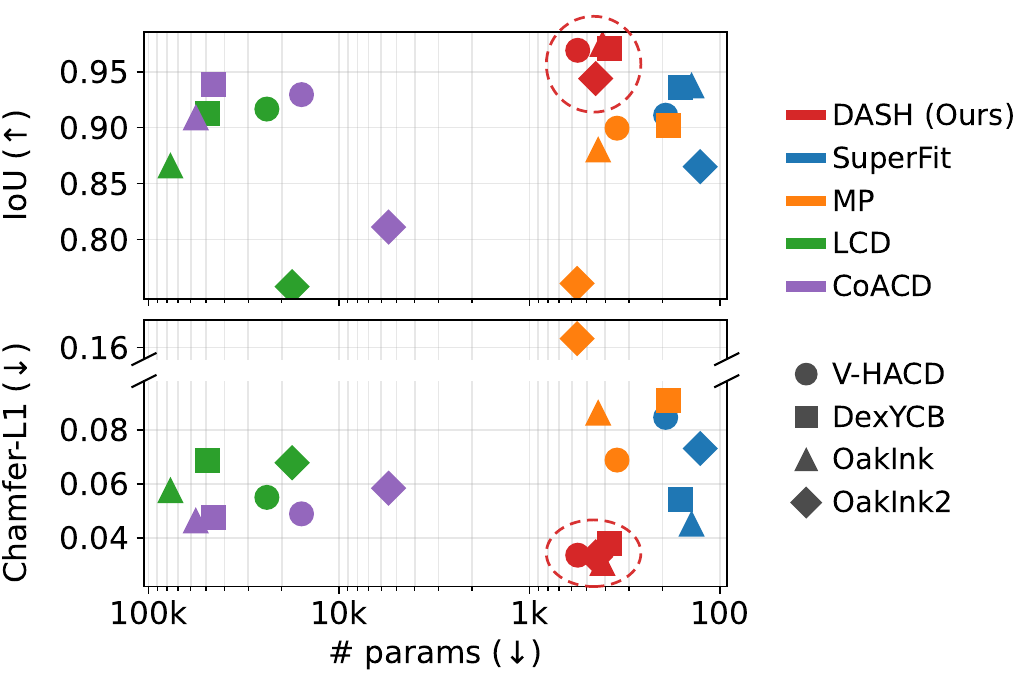}
\caption{IoU and Chamfer-$L_1$ versus the number of parameters on four benchmarks.}
\label{fig:compare_plot}
\end{figure}

Primitive-based abstraction methods~\cite{paschalidou2019superquadrics,liu2022ems,wu2022nb,liu2023marching,superfit} describe a shape with a few hundred parameters, but their accuracy is limited by the restricted expressiveness of each primitive.
Convex decomposition methods make the opposite trade-off.
Approximate methods such as V-HACD~\cite{mamou2016volumetric} and CoACD~\cite{wei2022coacd} describe a shape as a \emph{union} of convex pieces, as do learned methods~\cite{deng2020cvxnet,chen2020bspnet,yang2026convex}.
Due to this union-based representation, every concavity must be approximated by additional convex pieces, and an accurate reconstruction requires tens of thousands of parameters.
CSG reconstruction methods~\cite{sharma2018csgnet,ren2021csgstump,kania2020ucsgnet,yu2022caprinet,yu2023d2csg} can subtract material, but their tree structure is either searched over a set of predefined primitives or fixed in advance.

In this paper, we propose \dash (Differentiable Assembly of Smooth Half-spaces), a CSG representation that is both compact and accurate.
Each leaf of a \dash tree is a convex body defined as the smooth intersection of learnable half-spaces, and internal nodes combine their children with smooth Boolean union, intersection, and difference.
Each half-space is bounded by a hyperplane with a learnable normal and offset.
Since the number of such hyperplanes may differ between bodies, the complexity of each body can adapt to the region it represents, which makes it more expressive than a parametric primitive.
The tree defines a single closed-form signed distance field (SDF) that is differentiable with respect to all parameters, so that the tree can be fitted to a target shape by gradient-based optimization.
With the difference operator, concave regions are represented by subtracting a few bodies rather than by adding many convex pieces.
\cref{fig:teaser} shows shapes represented by \dash trees.

Before a \dash tree can be fitted, its topology and its initial bodies must be determined, and we derive both from the geometry of the input shape.
The Alternating Sum of Volumes (ASV)~\cite{tang1991asv, tang1991asv2} alternately subtracts and adds the convex hulls of successive residuals, starting from the convex hull of a shape.
We initialize the \dash tree by convex decomposition--based ASV (CD-ASV), which decomposes each residual into convex bodies with a learned convex decomposition~\cite{yang2026convex} instead of replacing it with its convex hull.
The initial convex hull and those bodies are the leaves of the \dash tree, while the alternating subtractions and additions correspond to its difference and union nodes.
Therefore, both the topology and the initial bodies are determined by the geometry, and every body lies close to the surface of the input mesh, which makes the tree a suitable starting point for the fitting.

After all hyperplanes are fitted jointly to the target SDF, a coarse-to-fine pruning procedure reduces the tree to a compact set of hyperplanes and bodies.
Most of the redundant hyperplanes and bodies are first removed by a differentiable parsimony loss that penalizes their expected numbers within a single optimization.
Since this loss acts on the value of the SDF, it can retain hyperplanes that change the SDF without moving the surface.
A greedy stage therefore refines the result by measuring the effect of each remaining hyperplane and body on the accuracy and removing it only if the accuracy is preserved.
Finally, hyperplanes shared by sibling bodies are factored out.

On four benchmarks~\cite{mamou2016volumetric,chao2021dexycb,oakink,oakink2}, our method achieves higher accuracy than primitive-based abstraction methods with a number of parameters of the same order (\cref{fig:compare_plot}).
It also achieves higher accuracy than convex decomposition methods with one to two orders of magnitude fewer parameters.

The main contributions of this work are summarized as follows:
\begin{itemize}
\item We propose \dash, a differentiable CSG tree whose leaves are convex bodies of learnable half-spaces and which defines a single closed-form SDF.
\item We introduce CD-ASV, an initialization that obtains the topology and the initial bodies of the \dash tree from the geometry of the input shape.
\item We propose a coarse-to-fine pruning procedure that combines a differentiable parsimony loss, greedy removal, and the factorization of shared hyperplanes.
\item We demonstrate on four benchmarks that our method achieves higher accuracy than primitive-based abstraction and convex decomposition methods, and that its analytic SDF can be used directly as collision geometry in a physics engine.
\end{itemize}

\section{Related Work}
\label{sec:related}

\paragraph{Convex decomposition.}
An exact convex decomposition of a polyhedron can require an unmanageable number of pieces, so approximate convex decomposition partitions a shape into pieces that are only approximately convex~\cite{lien2007acd,mamou2009hacd,ghosh2013facd}.
V-HACD~\cite{mamou2016volumetric} voxelizes the shape and recursively splits it with axis-aligned clipping planes, and CoACD~\cite{wei2022coacd} selects the cutting planes by tree search under a collision-aware concavity metric.
Learning-based methods regress hyperplane arrangements (CvxNet~\cite{deng2020cvxnet}, BSP-Net~\cite{chen2020bspnet}) or learn the decomposition from feature fields~\cite{yang2026convex}.
All of these methods represent a shape as a union of convex pieces, each described by its own set of faces or hyperplanes, so that every concavity must be covered by additional pieces.
We use convex decomposition only to turn each residual into bodies that alternate between voids and solids, and each body is then represented by a small number of fitted hyperplanes.

\paragraph{Primitive-based shape abstraction.}
Shape abstraction approximates a shape with a small number of volumetric primitives, such as cuboids~\cite{tulsiani2017abstraction,zou2017prnn,yang2021cuboid} and superquadrics~\cite{barr1981superquadrics}.
Superquadrics have been fitted by learning~\cite{paschalidou2019superquadrics,paschalidou2020hierarchical}, probabilistic inference~\cite{liu2022ems,wu2022nb}, progressive marching~\cite{liu2023marching}, and structure-aware abstraction~\cite{wang2025lightsq}.
Other works use deformable or support-function primitives~\cite{paschalidou2021neuralparts,park2025mdsf}.
SuperFit~\cite{superfit} iteratively fits superfrusta to the unexplained residual of a shape and assembles them by smooth union.
Since each of these primitives is defined by a fixed parametric form with a small number of parameters, regions that deviate from this form are reconstructed with limited accuracy, and most of these methods combine the primitives only by union.
In contrast, each leaf of \dash is a convex body with individually learnable hyperplanes, and \dash trees combine these leaves with union, intersection, and difference.

\paragraph{CSG reconstruction.}
InverseCSG~\cite{du2018inversecsg} converts a mesh into a CSG tree by detecting primitives with geometric processing and searching for their Boolean combination with a synthesis solver.
Neural shape parsers~\cite{sharma2018csgnet,sharma2022csgnet} predict CSG trees from shapes, and several methods learn CSG trees without ground-truth trees~\cite{kania2020ucsgnet,ren2021csgstump,yu2022caprinet,ren2022extrudenet,yu2023d2csg}.
CSG representations have also been built from boundary-sampled half-spaces~\cite{du2021bsh}, neural half-spaces~\cite{guo2022nhrep} and differentiable Boolean operators~\cite{liu2024fuzzyboolean}.
Most of these methods either search for the tree over a fixed vocabulary of simple primitives or assemble it in a fixed order of Boolean layers, so its depth does not follow the shape.
We instead derive the topology from the geometry through CD-ASV, a variant of the Alternating Sum of Volumes (ASV) decomposition~\cite{tang1991asv} originally developed for the recognition of form features in solid models~\cite{kim1992recognition}.
The subsequent optimization therefore starts from a valid tree and is limited to fitting and simplifying it.

\begin{figure}[t]
\centering
\captionsetup{singlelinecheck=false,justification=raggedright}
\setlength{\tabcolsep}{0pt}
\renewcommand{\arraystretch}{0.9}
\newcommand{\taupanel}[1]{\includegraphics[width=0.155\linewidth]{fig/tau/#1}}
\begin{tabular}{cccccc}
\taupanel{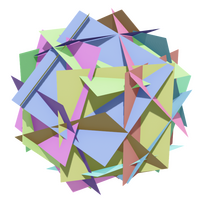} & \taupanel{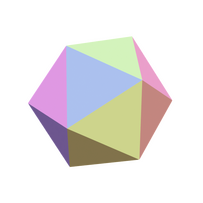} & \taupanel{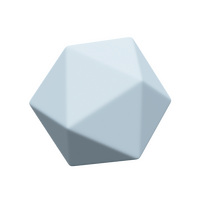} & \taupanel{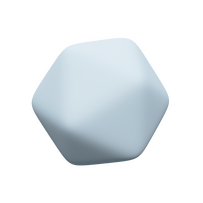} & \taupanel{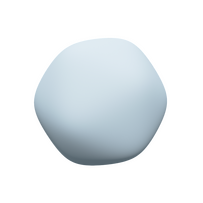} & \taupanel{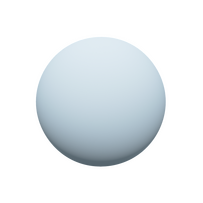} \\[1pt]
\scriptsize $20$ planes & \scriptsize $\tau\!\to\!0$ & \scriptsize $\tau=0.01$ & \scriptsize $\tau=0.05$ & \scriptsize $\tau=0.11$ & \scriptsize $\tau=0.37$ \\
\end{tabular}
\vspace{-4pt}
\caption{Convex bodies of the same hyperplanes with different temperatures $\tau$.}
\label{fig:supp_tau}
\end{figure}

\section{Method}
\label{sec:method}

\begin{figure*}[t]
\centering
\includegraphics[width=\linewidth]{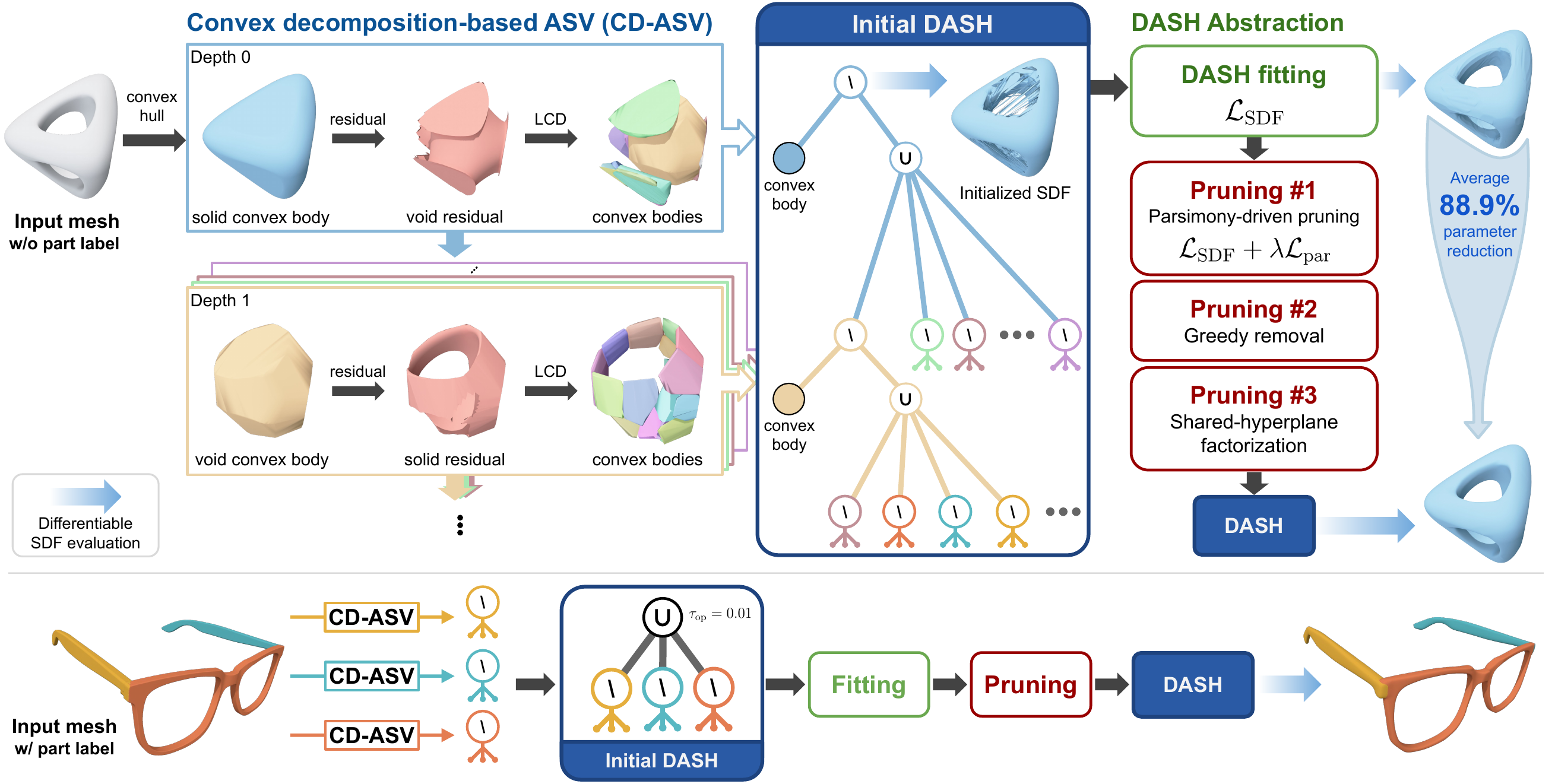}
\caption{Overview of our pipeline. The convex hull of the input mesh forms the root solid, and each residual is decomposed by LCD~\cite{yang2026convex} into bodies that alternate between voids and solids with increasing depth (\cref{sec:asv}). The tree is then fitted (\cref{sec:fit}) and simplified (\cref{sec:prune}). Bottom shows the same pipeline on a mesh with part labels.}
\label{fig:pipeline}
\end{figure*}

\cref{sec:rep} introduces \dash, our differentiable CSG representation.
\cref{sec:asv} describes CD-ASV, our initialization that derives the topology and the initial bodies of the tree from the target geometry.
\cref{sec:fit} details the joint fitting of all hyperplanes to the target SDF, and \cref{sec:prune} presents the coarse-to-fine pruning procedure that simplifies the fitted tree.
\cref{fig:pipeline} shows an overview of our pipeline.

% --------------------------------------------------------------
\subsection{Representation}
\label{sec:rep}

\paragraph{Convex body.}
A convex body $\mathcal{C}$ is the intersection of $K$ half-spaces,
\begin{equation}
\mathcal{C} = \bigcap_{k=1}^{K} \{\mathbf{p}\in\mathbb{R}^3 \mid \langle \hat{\mathbf{n}}_k,\mathbf{p}\rangle - o_k \le 0\},
\end{equation}
with unit outward normals $\hat{\mathbf{n}}_k$ and offsets $o_k$.
Its signed distance is approximated by $f_{\mathcal{C}}(\mathbf{p})=\max_k(\langle\hat{\mathbf{n}}_k,\mathbf{p}\rangle-o_k)$, which is exact inside the body and a lower bound on the distance outside.
Since the maximum passes gradients only to the active hyperplane, we replace it by the smooth maximum
\begin{equation}
\label{eq:body}
\tilde f_{\mathcal{C}}(\mathbf{p}) = s\,\tau \log \sum_{k=1}^{K} \exp\!\Big(\tfrac{\langle\hat{\mathbf{n}}_k,\mathbf{p}\rangle-o_k}{\tau}\Big),
\end{equation}
where the learnable temperature $\tau>0$ controls the sharpness of the edges (see \cref{fig:supp_tau}) and $s>0$ is a learnable scale.
The number of hyperplanes $K$ may differ between bodies, and a single half-space ($K=1$) is allowed.

\paragraph{CSG tree.}
Internal nodes combine their children $f_1,\dots,f_n$ with smooth Boolean operators, and a difference node subtracts its second child $f_B$ from its first child $f_A$,
\begin{align}
f_{\cup} &= -\tau_{\mathrm{op}}\log\textstyle\sum_i \exp(-f_i/\tau_{\mathrm{op}}),\\
f_{\cap} &= \phantom{-}\tau_{\mathrm{op}}\log\textstyle\sum_i \exp(f_i/\tau_{\mathrm{op}}),\\
f_{\setminus} &= f_{\cap}(f_A,-f_B),
\end{align}
where each node has its own learnable temperature $\tau_{\mathrm{op}}$.
Evaluating the tree bottom-up gives a single closed-form function $\tilde f_{\Theta}(\mathbf{p})$, where $\Theta$ collects all hyperplanes, temperatures, and scales.
We refer to $\tilde f_{\Theta}$ as the SDF of the tree, although the smooth operators make it an approximation of the exact signed distance.
A tree with $P$ hyperplanes, $T_{\mathrm{op}}$ operator temperatures, and $B$ bodies has $3P + T_{\mathrm{op}} + 2B$ parameters, since each hyperplane is described by a normal direction and an offset and each body by a temperature and a scale.

% --------------------------------------------------------------
\subsection{Convex Decomposition-Based ASV}
\label{sec:asv}

The CSG tree is initialized by convex decomposition--based ASV (CD-ASV), a variant of ASV~\cite{tang1991asv}, as illustrated in \cref{fig:pipeline}.
As in ASV, the convex hull of the input mesh is the root convex body.
At each depth, the residual of a body with respect to the input mesh is decomposed by LCD~\cite{yang2026convex}, and the resulting convex bodies form the next depth.
The subtrees of the child bodies are combined by a union and subtracted from their parent body, so the bodies alternate between solids and voids with increasing depth.
The recursion is limited to a fixed depth, and bodies smaller than a fixed fraction of the mesh volume are discarded.
Each body is initialized with at most $16$ of its facet planes, selected by farthest-point sampling of their normals.

The input mesh is divided into semantic parts, and CD-ASV is applied to each part, so that the details of the input mesh are preserved in the subsequent fitting.
PartField~\cite{partfield} is used for the part segmentation, and the details are given in the supplementary material.
The per-part \dash trees are combined into a single tree by a top-level union (see \cref{fig:pipeline}), which is fitted jointly in \cref{sec:fit}.

Since every body is derived from the input mesh and is located close to its surface, the resulting tree is a suitable initialization for the fitting.

% --------------------------------------------------------------
\subsection{Fitting}
\label{sec:fit}

We fit all parameters $\Theta$ jointly to the ground-truth SDF $f$ of the normalized target mesh by minimizing a surface-weighted squared error,
\begin{equation}
\label{eq:loss}
\mathcal{L}_\textrm{SDF}(\Theta)=\frac{\sum_{i=1}^{N} w_i\big(\tilde f_{\Theta}(\mathbf{p}_i)-f(\mathbf{p}_i)\big)^2}{\sum_{i=1}^{N} w_i},
\end{equation}
with weights $w_i=\exp(-|f(\mathbf{p}_i)|/\sigma)$ and $\sigma=0.05$.
The weights concentrate the fit near the surface, which determines the reconstructed shape.
The samples $\mathbf{p}_i$ are drawn from a mixture of near-surface and uniform points, so that the field is also constrained away from the surface.
The same loss is used for every refit in the remainder of the pipeline.

% --------------------------------------------------------------
\subsection{Pruning and Factorization}
\label{sec:prune}

The fitted tree reproduces the target accurately but is redundant, because the initialization assigns up to $16$ hyperplanes to every body.
We simplify it from coarse to fine in three stages.
Stage~1 removes hyperplanes and bodies jointly within a single differentiable optimization.
Stage~2 then examines the remaining hyperplanes and bodies individually and removes each of them only if the accuracy is preserved, and Stage~3 factors out hyperplanes shared by sibling bodies.
Implementation details of all stages are given in the supplementary material.

\paragraph{Pruning Stage 1: parsimony-driven pruning.}
Deciding which of hundreds of hyperplanes to remove is a combinatorial problem.
We relax it with the parsimony loss of SuperFit~\cite{superfit} and extend this loss from primitives to hyperplanes and bodies.
We attach a gate $q_{bk}\in(0,1)$ to every hyperplane $k$ of body $b$ and a gate $Q_b\in(0,1)$ to every body, which act as existence variables.
The gates are sampled from a binary Concrete relaxation~\cite{maddison2017concrete} of a learnable logit $\alpha$,
\begin{equation}
q=\textrm{sigmoid} \Big(\tfrac{\alpha+\log u-\log(1-u)}{T}\Big),\quad u\sim\mathcal{U}(0,1),
\end{equation}
where the temperature $T$ is annealed during the optimization.
A hyperplane whose $q_{bk}$ approaches zero no longer constrains its body, and a body whose $Q_b$ approaches zero becomes empty,
\begin{align}
\tilde f_b(\mathbf{p}) &= s\,\tau\log\sum_{k}\exp\!\Big(\tfrac{q_{bk}\,\ell_{bk}(\mathbf{p})-(1-q_{bk})\,C}{\tau}\Big),\\
f_b^{*}(\mathbf{p}) &= Q_b\,\tilde f_b(\mathbf{p})+(1-Q_b)\,\beta,
\end{align}
where $\ell_{bk}(\mathbf{p})=\langle\hat{\mathbf{n}}_{bk},\mathbf{p}\rangle-o_{bk}$, $C$ is a large constant, and $\beta>0$ is an SDF value that marks a point as outside.
The parsimony loss penalizes the expected numbers of hyperplanes and bodies,
\begin{equation}
\label{eq:parsimony}
\mathcal{L}_\textrm{par}=\frac{1}{P}\sum_{b\in\mathcal{B}}Q_b\Big(\sum_{k} q_{bk}+w_B\Big),
\end{equation}
where $P$ is the number of hyperplanes before Stage~1 and $\mathcal{B}$ is the set of all bodies.
The constant $w_B$ charges every body the cost of $w_B$ hyperplanes, which encourages the removal of entire bodies in addition to individual hyperplanes.
Stage~1 minimizes the total loss
\begin{equation}
\label{eq:total}
\mathcal{L}=\mathcal{L}_\textrm{SDF}+\lambda\,\mathcal{L}_\textrm{par}.
\end{equation}
The weight $\lambda$ controls the trade-off between accuracy and the number of hyperplanes and bodies.

\paragraph{Pruning Stage 2: greedy hyperplane and body removal.}
Stage~1 optimizes the value of the SDF, whereas the accuracy depends only on its sign.
A hyperplane that changes the value without moving the surface can therefore be retained by Stage~1.
Stage~2 removes such hyperplanes by measuring the effect of every removal directly.
Both hyperplanes and bodies are candidates, since removing a hyperplane only enlarges its body and cannot eliminate a redundant body.
To avoid redundant computation, we cache the values of all subtrees and re-evaluate only the path from the modified body to the root for each candidate.
For a body with $z_k=(\langle\hat{\mathbf{n}}_k,\mathbf{p}\rangle-o_k)/\tau$, removing hyperplane $k$ changes the log-sum-exp $\mathrm{LSE}=\log\sum_{j}\exp(z_j)$ of \cref{eq:body} to
\begin{equation}
\label{eq:loo}
\mathrm{LSE}_{-k}=\mathrm{LSE}+\log\big(1-\exp(z_k-\mathrm{LSE})\big),
\end{equation}
and removing a body replaces its value by $\beta$.
\Cref{eq:loo} yields $\mathrm{LSE}_{-k}$ for all hyperplanes $k$ of a body from a single evaluation of $\mathrm{LSE}$.
The candidates are ranked in descending order of the IoU after their individual removal and then tested in this order.
Each removal is kept only if it preserves the accuracy of the whole shape and of every part.
Refitting after the removals moves the remaining hyperplanes and can make further removals possible, so the procedure is repeated for several rounds.

\paragraph{Pruning Stage 3: shared-hyperplane factorization.}
Half-spaces that are intersection factors of different union children are regarded as shared if their normals and offsets are close.
They are replaced by a single half-space $h$ with their mean offset and normalized mean normal.
For children $j$ of the form $(h_j\cap X_j)\setminus R_j$, where $h_j$ is the shared half-space, $X_j$ is the convex body of the other hyperplanes, and $R_j$ is a subtree, $h$ can be factored out of these children,
\begin{equation}
\label{eq:factor}
\begin{split}
\textstyle\bigcup_j \big((h_j\cap X_j)\setminus R_j\big) &\approx \textstyle\bigcup_j \big((h\cap X_j)\setminus R_j\big)\\
&= h \cap \textstyle\bigcup_j (X_j\setminus R_j) .
\end{split}
\end{equation}
When the shared half-space forms a body on its own, or is shared by only a subset of the children, $h$ is factored out in a similar way, as detailed in the supplementary material.
Finally, we refit the factorized tree as described in \cref{sec:fit} to obtain the final model.
\section{Experiments}
\label{sec:experiments}

\begin{table*}[t]
\centering
\caption{Comparison on four benchmarks. Objects on which any baseline failed are excluded from the averages, and the number of objects included in the averages is indicated in parentheses. \# params: number of parameters. IoU: volumetric IoU ($10^6$ points). CD: Chamfer-$L_1$.}
\label{tab:main}
\resizebox{\linewidth}{!}{%
\begin{tabular}{l | rcc | rcc | rcc | rcc}
\toprule
& \multicolumn{3}{c|}{V-HACD (53)} & \multicolumn{3}{c|}{DexYCB (20)} & \multicolumn{3}{c|}{OakInk (84)} & \multicolumn{3}{c}{OakInk2 (98)} \\
Method & \# params & IoU$\uparrow$ & CD$\downarrow$ & \# params & IoU$\uparrow$ & CD$\downarrow$ & \# params & IoU$\uparrow$ & CD$\downarrow$ & \# params & IoU$\uparrow$ & CD$\downarrow$ \\
\midrule
SuperFit~\cite{superfit}         & \textbf{192.6} & 0.9111 & 0.0846 & \textbf{161.0} & 0.9359 & 0.0541 & \textbf{140.8} & 0.9373 & 0.0451 & \textbf{126.8} & 0.8651 & 0.0731 \\
MP~\cite{liu2023marching}        & 346.8 & 0.8995 & 0.0688 & 187.0 & 0.9018 & 0.0907 & 435.3 & 0.8800 & 0.0862 & 561.9 & 0.7607 & 0.1639 \\
LCD~\cite{yang2026convex}        & 23930.1 & 0.9166 & 0.0550 & 49140.2 & 0.9124 & 0.0688 & 76782.9 & 0.8657 & 0.0575 & 17627.3 & 0.7579 & 0.0678 \\
CoACD~\cite{wei2022coacd}        & 15739.5 & 0.9295 & 0.0489 & 45679.2 & 0.9385 & 0.0476 & 56543.0 & 0.9088 & 0.0463 & 5490.8 & 0.8111 & 0.0584 \\
\midrule
\dash (Ours)                     & 557.8 & \textbf{0.9691} & \textbf{0.0336} & 378.2 & \textbf{0.9709} & \textbf{0.0379} & 413.8&  \textbf{0.9745}&  \textbf{0.0306}& 448.9 & \textbf{0.9439} & \textbf{0.0330} \\
\bottomrule
\end{tabular}%
}
\end{table*}

\begin{figure*}[!t]
\centering
\setlength{\tabcolsep}{0pt}
\renewcommand{\arraystretch}{1}
\newlength{\qlab}\settowidth{\qlab}{\footnotesize SuperFit~\cite{superfit}}\addtolength{\qlab}{3pt}
\newlength{\qh}\setlength{\qh}{\dimexpr(\linewidth-\qlab)*800/6541\relax}
\newsavebox{\qimg}\newsavebox{\qtxt}
\newcommand{\qrow}[1]{\raisebox{0.5\qh}{\makebox[\qlab]{\footnotesize #1}}}
\newcommand{\qgt}[1]{\includegraphics[height=\qh]{fig/compare/#1_GT.png}}
\newcommand{\qcell}[5]{\sbox{\qimg}{\includegraphics[height=\qh]{fig/compare/#1_#2.png}}%
\sbox{\qtxt}{\scriptsize #3}\ifdim\wd\qtxt>\wd\qimg\errmessage{fig:compare: '#3' is wider than its image}\fi
\vtop{\hbox{\usebox{\qimg}}\nointerlineskip\hbox to \wd\qimg{\hss\usebox{\qtxt}\hss}}}
\begin{tabular}{@{}cccccccccccc@{}}
\qrow{SuperFit~\cite{superfit}} & \qcell{Hand1}{SuperFit}{254}{0.9420}{0.0496} & \qcell{sword}{SuperFit}{134}{0.9078}{0.0461} & \qcell{casting}{SuperFit}{359}{0.8168}{0.0809} & \qcell{contactpose_fryingpan}{SuperFit}{134}{0.7140}{0.0353} & \qcell{dancer2}{SuperFit}{149}{0.8165}{0.0335} & \qcell{venus}{SuperFit}{194}{0.9497}{0.0527} & \qcell{Teapot}{SuperFit}{284}{0.9054}{0.0561} & \qcell{stanley_pincer}{SuperFit}{164}{0.9000}{0.0310} & \qcell{contactpose_binoculars}{SuperFit}{224}{0.9633}{0.0504} & \qcell{dispenser9}{SuperFit}{59}{0.9446}{0.0515} & \qcell{O02_0048_00001}{SuperFit}{224}{0.9316}{0.0439} \\[4pt]
\qrow{MP~\cite{liu2023marching}} & \qcell{Hand1}{MP}{253}{0.9203}{0.0597} & \qcell{sword}{MP}{99}{0.8594}{0.0622} & \qcell{casting}{MP}{891}{0.7612}{0.0735} & \qcell{contactpose_fryingpan}{MP}{33}{0.2045}{1.6525} & \qcell{dancer2}{MP}{77}{0.7162}{0.1469} & \qcell{venus}{MP}{231}{0.9430}{0.0591} & \qcell{Teapot}{MP}{660}{0.8904}{0.0664} & \qcell{stanley_pincer}{MP}{154}{0.8557}{0.0391} & \qcell{contactpose_binoculars}{MP}{330}{0.9489}{0.0596} & \qcell{dispenser9}{MP}{132}{0.9332}{0.0521} & \qcell{O02_0048_00001}{MP}{319}{0.9301}{0.0424} \\[4pt]
\qrow{LCD~\cite{yang2026convex}} & \qcell{Hand1}{LCD}{33027}{0.9406}{0.0544} & \qcell{sword}{LCD}{24474}{0.9303}{0.0426} & \qcell{casting}{LCD}{19062}{0.6909}{0.0817} & \qcell{contactpose_fryingpan}{LCD}{21480}{0.5461}{0.0423} & \qcell{dancer2}{LCD}{26442}{0.8318}{0.0329} & \qcell{venus}{LCD}{14226}{0.9619}{0.0502} & \qcell{Teapot}{LCD}{63675}{0.7587}{0.0885} & \qcell{stanley_pincer}{LCD}{101550}{0.9101}{0.0286} & \qcell{contactpose_binoculars}{LCD}{34836}{0.9623}{0.0541} & \qcell{dispenser9}{LCD}{58005}{0.9695}{0.0328} & \qcell{O02_0048_00001}{LCD}{17112}{0.9127}{0.0514} \\[4pt]
\qrow{CoACD~\cite{wei2022coacd}} & \qcell{Hand1}{CoACD}{38265}{0.9496}{0.0445} & \qcell{sword}{CoACD}{15396}{0.9118}{0.0445} & \qcell{casting}{CoACD}{8796}{0.8482}{0.0537} & \qcell{contactpose_fryingpan}{CoACD}{10386}{0.5227}{0.0494} & \qcell{dancer2}{CoACD}{17151}{0.7684}{0.0452} & \qcell{venus}{CoACD}{3759}{0.9658}{0.0422} & \qcell{Teapot}{CoACD}{39513}{0.9075}{0.0591} & \qcell{stanley_pincer}{CoACD}{93915}{0.8831}{0.0347} & \qcell{contactpose_binoculars}{CoACD}{28470}{0.9763}{0.0430} & \qcell{dispenser9}{CoACD}{46377}{0.9687}{0.0322} & \qcell{O02_0048_00001}{CoACD}{6561}{0.9381}{0.0405} \\[4pt]
\qrow{\begin{tabular}{@{}c@{}}\dash\\(Ours)\end{tabular}} & \qcell{Hand1}{DASH}{610}{0.9787}{0.0281} & \qcell{sword}{DASH}{374}{0.9787}{0.0208} & \qcell{casting}{DASH}{997}{0.9667}{0.0319} & \qcell{contactpose_fryingpan}{DASH}{606}{}{} & \qcell{dancer2}{DASH}{682}{0.9343}{0.0160} & \qcell{venus}{DASH}{598}{0.9815}{0.0297} & \qcell{Teapot}{DASH}{1274}{0.9798}{0.0289} & \qcell{stanley_pincer}{DASH}{450}{}{} & \qcell{contactpose_binoculars}{DASH}{685}{}{} & \qcell{dispenser9}{DASH}{194}{}{} & \qcell{O02_0048_00001}{DASH}{760}{0.9789}{0.0229} \\[4pt]
\qrow{GT} & \qgt{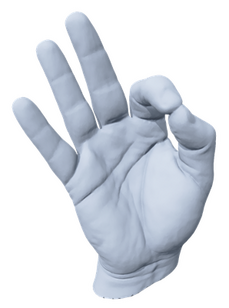} & \qgt{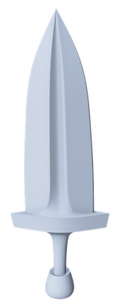} & \qgt{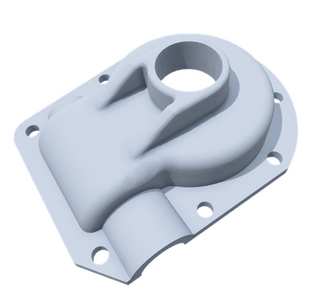} & \qgt{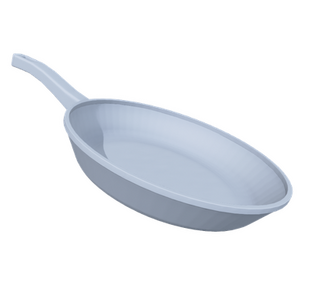} & \qgt{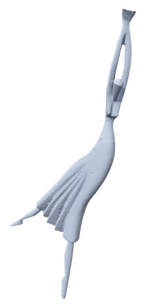} & \qgt{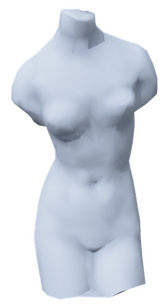} & \qgt{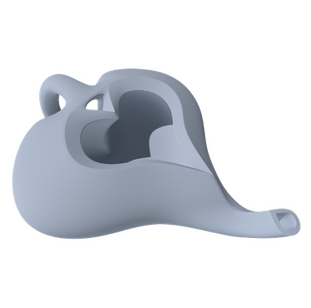} & \qgt{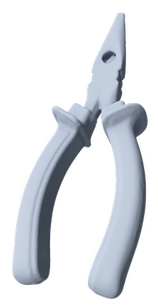} & \qgt{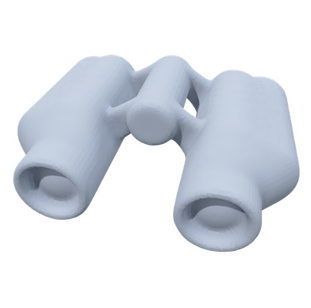} & \qgt{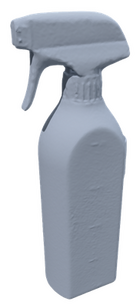} & \qgt{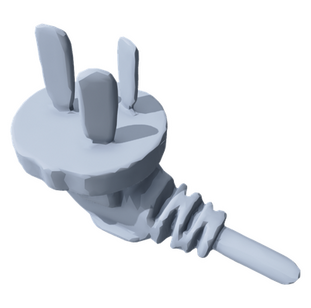} \\
\end{tabular}
\caption{Qualitative comparison. The number below each result is the number of parameters. More results on V-HACD~\cite{mamou2016volumetric}, DexYCB~\cite{chao2021dexycb}, OakInk~\cite{oakink}, and OakInk2~\cite{oakink2} are provided in the supplementary material.}
\label{fig:compare}
\end{figure*}

\begin{figure}[t]
\centering
\includegraphics[width=\linewidth]{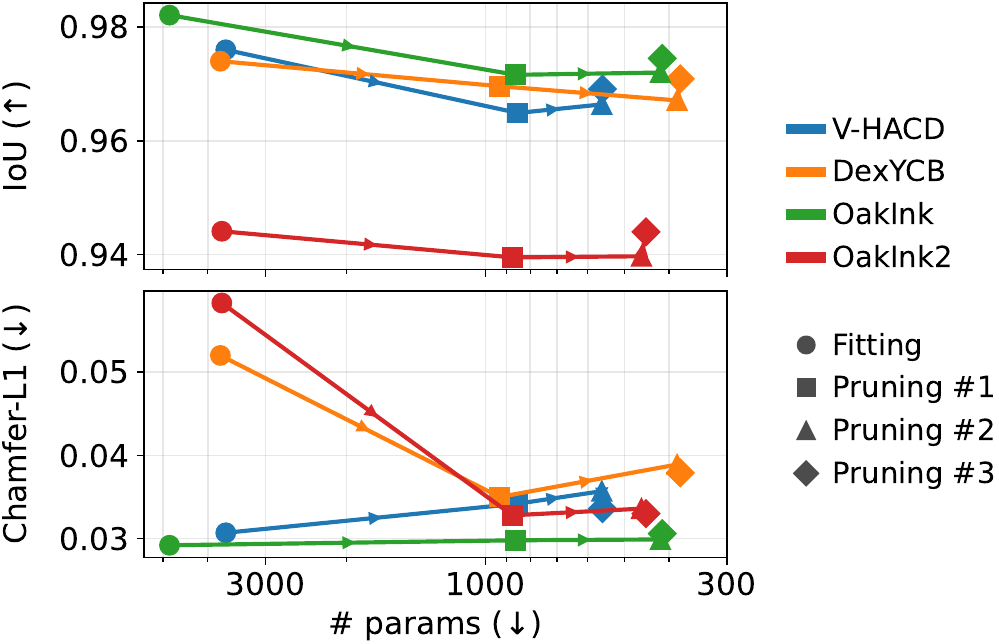}
\caption{IoU and Chamfer-$L_1$ versus the number of parameters after each stage of our pipeline, averaged over the objects used in \cref{tab:main}.}
\label{fig:stages_plot}
\vspace{-12pt}
\end{figure}

% \vspace{-8pt}
\begin{figure}[t]
\centering
\setlength{\tabcolsep}{8pt}
\setlength{\unitlength}{0.25\linewidth}
\begin{tabular}{ccc}
\begin{picture}(1,1.1730)\put(0,0){\includegraphics[width=\unitlength]{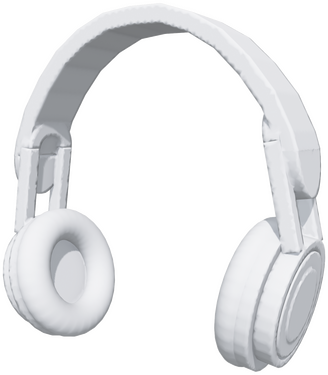}}\put(0.603,0.004){\color{red}\linethickness{1pt}\dashbox{0.02}(0.395,0.480){}}\end{picture} &
\begin{picture}(1,1.1730)\put(0,0){\includegraphics[width=\unitlength]{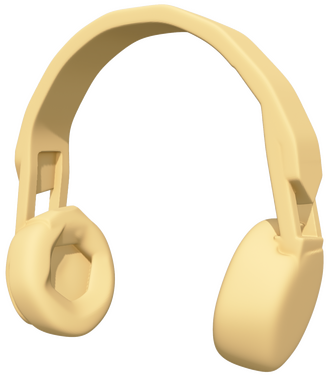}}\put(0.603,0.004){\color{red}\linethickness{1pt}\dashbox{0.02}(0.395,0.480){}}\end{picture} &
\begin{picture}(1,1.1730)\put(0,0){\includegraphics[width=\unitlength]{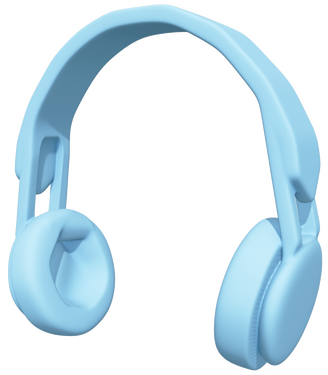}}\put(0.603,0.004){\color{red}\linethickness{1pt}\dashbox{0.02}(0.395,0.480){}}\end{picture} \\
\small GT & \small w/o factorization & \small w/ factorization \\
\end{tabular}
\vspace{-6pt}
\caption{Reconstructions of a headset obtained without and with the factorization of Stage~3.}
\label{fig:factor}
\vspace{-4pt}
\end{figure}
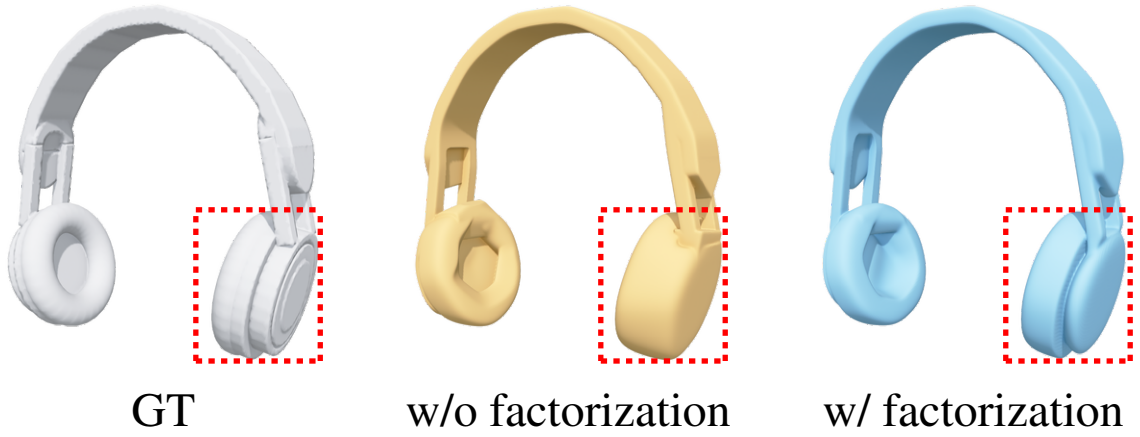

% \begin{figure}[t]
% \centering
% \setlength{\tabcolsep}{1pt}
% \renewcommand{\arraystretch}{0.9}
% \setlength{\unitlength}{0.45\linewidth}
% \newcommand{\pplab}[1]{\put(0.025,0.600){\small #1}}
% \newcommand{\ppbox}{\put(0.434,0.483){\color{red}\linethickness{0.5pt}\dashbox{0.012}(0.159,0.193){}}\put(0.008,0.139){\color{red}\linethickness{0.5pt}\dashbox{0.012}(0.649,0.168){}}}
% \begin{tabular}{cc}
% \begin{picture}(1,0.6805)\put(0,0){\includegraphics[width=\unitlength]{fig/perpart_comparison/ASV_comp_gt_rgba.png}}\ppbox\pplab{GT}\end{picture} &
% \begin{picture}(1,0.6805)\put(0,0){\includegraphics[width=\unitlength]{fig/perpart_comparison/ASV_comp_parts_rgba.png}}\pplab{Part labels}\end{picture} \\
% \begin{picture}(1,0.6805)\put(0,0){\includegraphics[width=\unitlength]{fig/perpart_comparison/ASV_comp_single_rgba.png}}\ppbox\pplab{Single}\end{picture} &
% \begin{picture}(1,0.6805)\put(0,0){\includegraphics[width=\unitlength]{fig/perpart_comparison/ASV_comp_ours_rgba.png}}\ppbox\pplab{Ours}\end{picture} \\
% \end{tabular}
% \caption{Reconstructions obtained with a single CD-ASV of the whole object and with a separate CD-ASV for each part. As shown in the dashed boxes, the per-part CD-ASV preserves finer details.}
% \label{fig:perpart}
% \end{figure}

\begin{figure}[t]
\centering
\setlength{\tabcolsep}{1pt}
\renewcommand{\arraystretch}{0.9}
\setlength{\unitlength}{0.323\linewidth}
\newcommand{\ppbox}{\put(0.434,0.483){\color{red}\linethickness{0.5pt}\dashbox{0.012}(0.159,0.193){}}\put(0.008,0.139){\color{red}\linethickness{0.5pt}\dashbox{0.012}(0.649,0.168){}}}
\begin{tabular}{ccc}
\begin{picture}(1,0.6805){\includegraphics[width=\unitlength]{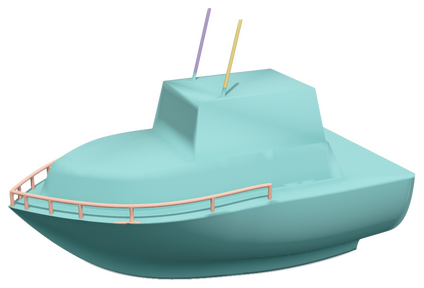}}\end{picture} &
\begin{picture}(1,0.6805)\put(0,0){\includegraphics[width=\unitlength]{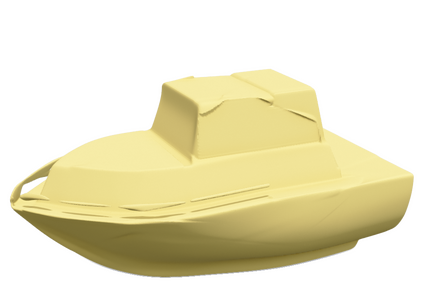}}\ppbox\end{picture} &
\begin{picture}(1,0.6805)\put(0,0){\includegraphics[width=\unitlength]{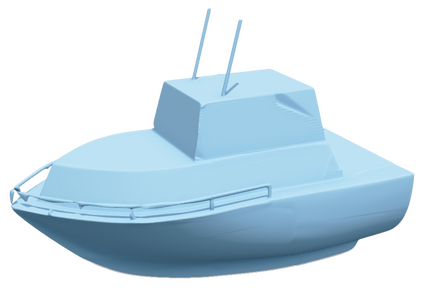}}\ppbox\end{picture} \\[1pt]
\small GT w/ part labels & \small Single & \small Ours \\
\end{tabular}
\vspace{-6pt}
\caption{Reconstructions of a boat obtained with a single CD-ASV of the whole object and with a separate CD-ASV for each part. As shown in the dashed boxes, the per-part CD-ASV preserves finer details.}
\label{fig:perpart}
\end{figure}

% --------------------------------------------------------------
\subsection{Setup}

\paragraph{Datasets.}
We evaluate on four collections of object meshes: the V-HACD benchmark~\cite{mamou2016volumetric}, household objects of DexYCB~\cite{chao2021dexycb}, and the objects of OakInk~\cite{oakink} and OakInk2~\cite{oakink2}.
Every mesh is centered and uniformly scaled into $[-2.7,2.7]^3$.
Since not every baseline produces a result for every object, the averages in \cref{tab:main} are taken over the objects for which all baselines succeeded.

\paragraph{Baselines.}
We compare against two primitive-based abstraction methods, SuperFit~\cite{superfit} with superfrusta and Marching Primitives (MP)~\cite{liu2023marching} with superquadrics.
We also compare against two convex decomposition methods, the learned convex decomposition (LCD)~\cite{yang2026convex} and CoACD~\cite{wei2022coacd}.
Since the optimal concavity tolerance of LCD varies across objects, LCD is run with $\epsilon\in\{0.10,0.05,0.03\}$, and the result with the highest IoU is reported for each object.
CoACD and SuperFit are run with their default thresholds.
\vspace{-8pt}
\paragraph{Metrics.}
The reconstructions of \dash, SuperFit, and MP are converted to meshes by occupancy-based dual contouring~\cite{hwang2024odc} on a $512^3$ grid, followed by decimation to $300$k faces.
LCD and CoACD are evaluated on the union of their convex polytopes.
Volumetric IoU is computed from $10^6$ points sampled uniformly in the bounding box enclosing both the ground-truth and the predicted meshes, enlarged by a margin of $0.02$.
Chamfer-$L_1$ is the sum of the mean $L_1$ nearest-neighbor distances from the predicted surface to the ground-truth surface and vice versa, where each surface is sampled with $150$k points.
Compactness is measured by the number of parameters: $3P+T_{\mathrm{op}}+2B$ for \dash (\cref{sec:rep}), $15N-1$ for SuperFit with $N$ superfrusta, $11N$ for MP with $N$ superquadrics, and three per vertex for convex decompositions, since a convex polytope is determined by its vertices.

% --------------------------------------------------------------
\subsection{Comparison}

\cref{tab:main} shows that our models attain the highest accuracy on every benchmark, with a number of parameters on the same order as the primitive-based abstractions and one to two orders of magnitude below the convex decompositions.
The primitive-based abstractions are compact, but since every primitive has a fixed parametric form, a region that departs from it can be refined only by adding another primitive.
The convex decompositions represent a shape as a union, so every concavity must be covered by additional convex pieces with many faces.
A body of \dash instead adapts both the number of its hyperplanes and the roundness of its edges to the region it represents.
At the same time, the CSG tree keeps the parameter count low, because a concavity is formed by subtraction rather than covered by additional pieces.
The margin is largest on OakInk2, where no baseline exceeds an IoU of 0.87.
\cref{fig:compare} shows a qualitative comparison with baselines.

% \cref{tab:main} compares our method with the four baselines on the four benchmarks.
% The primitive-based abstractions are compact, but their accuracy is clearly lower than that of our models.
% The convex decompositions are less accurate than our models even though they use one to two orders of magnitude more parameters.
% Their parameter count is high because every concavity must be approximated by additional convex pieces with many faces.
% Our models combine a number of parameters on the same order as the primitive-based abstractions with the highest accuracy on every benchmark.
% \cref{fig:compare} shows qualitative comparison with baselines.

% --------------------------------------------------------------
\subsection{Ablation Studies}

\paragraph{Progressive stages.}
\cref{fig:stages_plot} shows the number of parameters, the IoU, and the Chamfer-$L_1$ distance after every step of the pipeline on all four benchmarks.
Stage~1 removes 75.2--82.2\% of the parameters of the fitted tree while the accuracy remains nearly unchanged, which indicates a high degree of redundancy in the fitted tree.
Stage~2 removes a further 34.3--58.8\% of the remaining parameters, predominantly in the first of its three rounds, and has only a minor effect on the accuracy.
Stage~3 removes few parameters on its own, and the overall reduction from the fitted tree is 84.7--91.5\%.
It factors out hyperplanes that sibling bodies share and gives each a temperature of its own, so that the temperature and the scale of a body serve only its remaining hyperplanes.
For the headset in \cref{fig:factor}, the same refit without the factorization does not improve the tree, while the factorized tree gains $0.014$ of IoU with ten fewer hyperplanes.

\begin{table}[t]
\centering
\caption{Ablation of the initialization on V-HACD. The fitting and pruning procedures are identical for both initializations.}
\label{tab:init}
\resizebox{\linewidth}{!}{%
\begin{tabular}{l | rrcc}
\toprule
Initialization & \# planes & \# params & IoU$\uparrow$ & CD$\downarrow$ \\
\midrule
LCD-based & 184.47 & 597.33 & 0.9645 & 0.0382 \\
CD-ASV (Ours) & \textbf{148.49} & \textbf{557.83} & \textbf{0.9691} & \textbf{0.0336} \\
\bottomrule
\end{tabular}%
}
\end{table}

\paragraph{Initialization.}
To evaluate the effect of CD-ASV, we replace it with a single union of the convex bodies of LCD~\cite{yang2026convex}, which has one operator temperature and one temperature per body.
The fitting and pruning procedures remain unchanged.
As shown in \cref{tab:init}, CD-ASV yields higher accuracy with fewer hyperplanes and parameters than the LCD-based initialization.
The relative reduction in parameters is smaller than that in hyperplanes, since the tree initialized by CD-ASV contains more operator temperatures than a single union.
We also apply CD-ASV to the whole shape instead of to each part, and thin structures are reconstructed less accurately in this setting.
In \cref{fig:perpart}, the per-part CD-ASV preserves the two antennas of the boat and reconstructs the railing along the bow more accurately.

\section{Applications}
\label{sec:applications}

\newcommand{\simimg}[3]{\includegraphics[width=#1]{#2}\llap{\raisebox{2pt}{\setlength{\fboxsep}{1pt}\colorbox{white}{\fontsize{5pt}{6pt}\selectfont #3}}\hspace{2pt}}}
\newsavebox{\simbox}
\newcommand{\simimglab}[4]{\sbox{\simbox}{\simimg{#1}{#2}{#3}}\usebox{\simbox}\llap{\makebox[\wd\simbox][l]{\raisebox{\dimexpr\ht\simbox-\height-2pt\relax}{\hspace{3pt}{\fontsize{7pt}{8pt}\selectfont\bfseries #4}}}}}

\begin{figure}[t]
\centering
\simimg{0.495\linewidth}{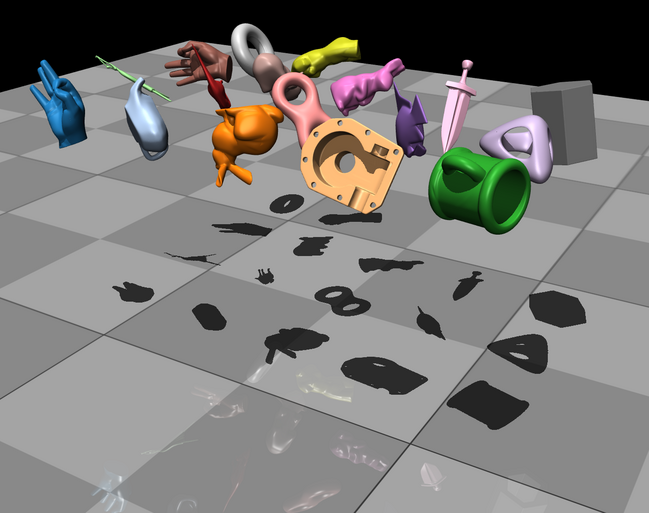}{0.000\,s}\hfill
\simimg{0.495\linewidth}{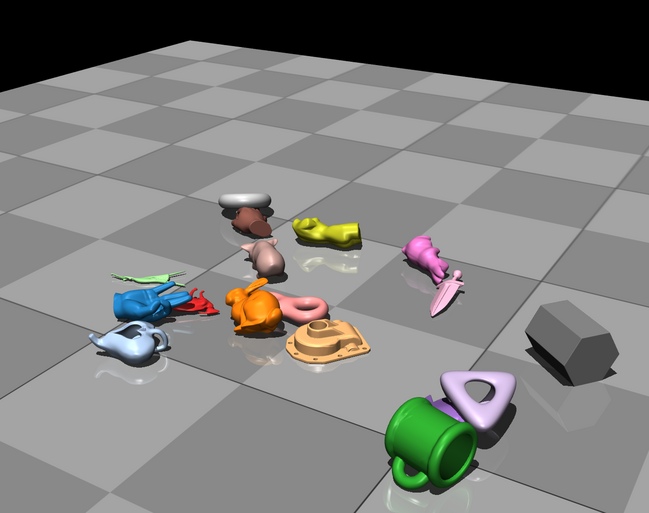}{4.000\,s}\\[2pt]
\simimg{0.2475\linewidth}{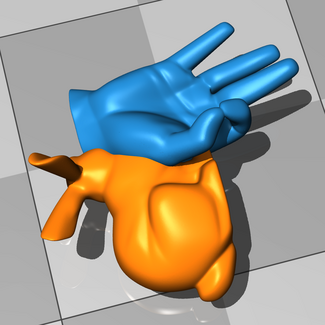}{0.000\,s}%
\simimg{0.2475\linewidth}{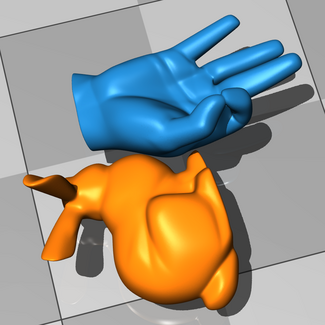}{0.034\,s}\hfill
\simimg{0.2475\linewidth}{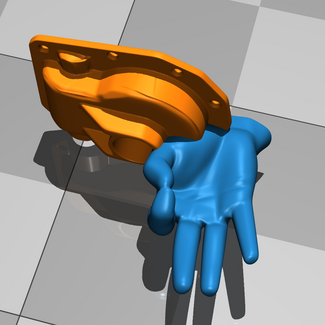}{0.000\,s}%
\simimg{0.2475\linewidth}{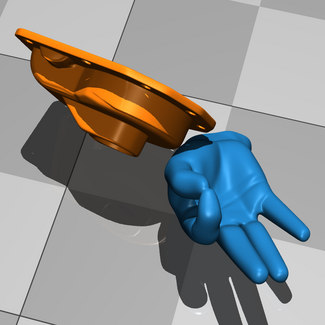}{0.180\,s}
\caption{Collision handling of \dash reconstructions in MuJoCo~\cite{todorov2012mujoco}, where the engine computes every contact from the analytic SDF of \dash. Top, reconstructions falling onto a floor under gravity. Bottom, two pairs that start interpenetrating and are pushed apart by the contact forces, without gravity.}
\label{fig:physics}
\end{figure}

\paragraph{Physics simulation.}
Since \dash provides an analytic SDF, it can be used in physics engines through their existing SDF collision interfaces.
\cref{fig:physics} shows an example in which \dash reconstructions fall under gravity in MuJoCo~\cite{todorov2012mujoco} and their collisions are handled by the engine.
Moreover, interpenetrating \dash reconstructions can also be separated, since the contacts between them are computed from their analytic SDFs.

\begin{figure}[t]
\centering
\setlength{\tabcolsep}{0pt}
\renewcommand{\arraystretch}{0.6}
\begin{tabular}{cccc}
\small GT ($\sigma=0$) & \small $\sigma=0.02$ & \small $\sigma=0.06$ & \small $\sigma=0.10$ \\
\includegraphics[width=0.25\linewidth]{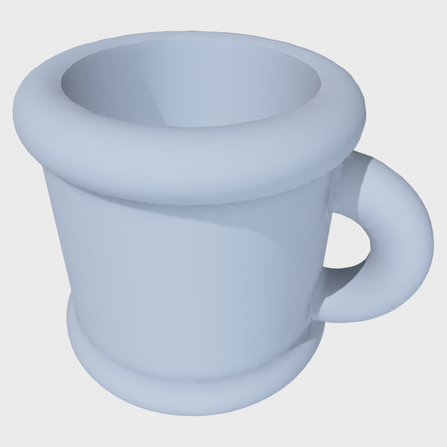} &
\includegraphics[width=0.25\linewidth]{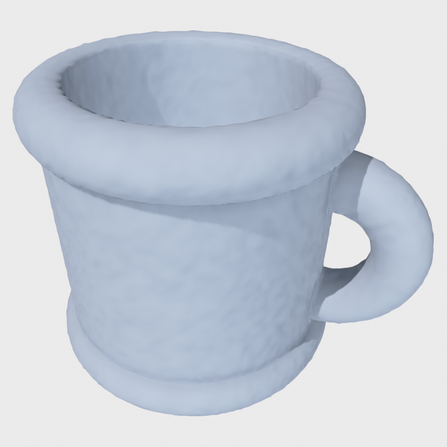} &
\includegraphics[width=0.25\linewidth]{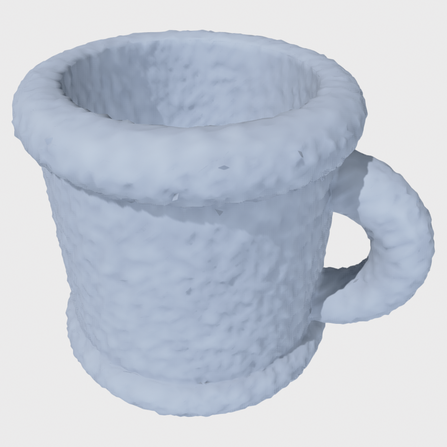} &
\includegraphics[width=0.25\linewidth]{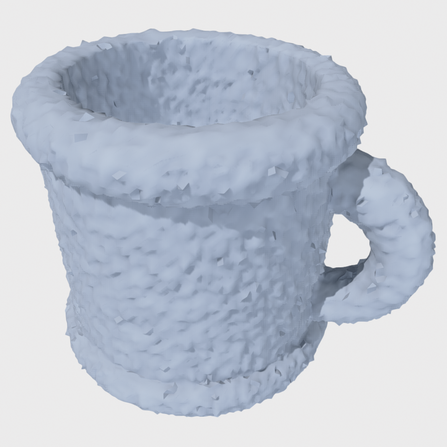} \\
\includegraphics[width=0.25\linewidth]{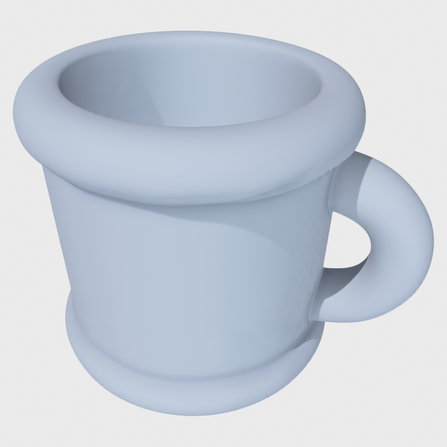} &
\includegraphics[width=0.25\linewidth]{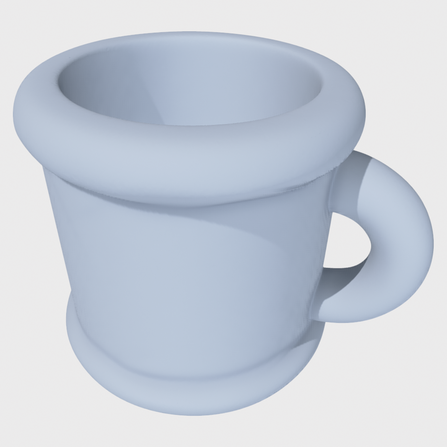} &
\includegraphics[width=0.25\linewidth]{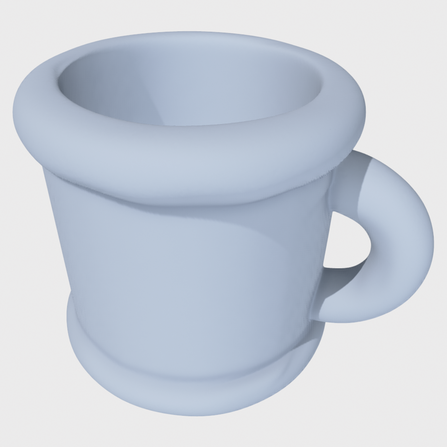} &
\includegraphics[width=0.25\linewidth]{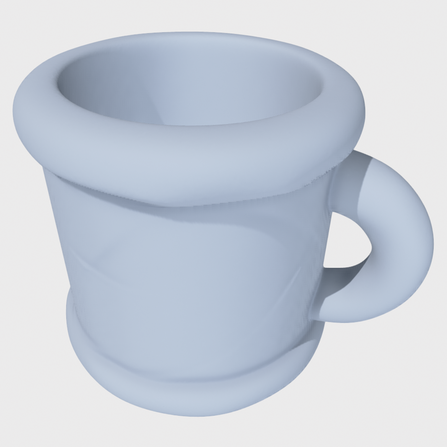} \\
\fontsize{6pt}{7pt}\selectfont 601 / 0.9892 / 0.0354 & \fontsize{6pt}{7pt}\selectfont 622 / 0.9892 / 0.0352 & \fontsize{6pt}{7pt}\selectfont 513 / 0.9863 / 0.0363 & \fontsize{6pt}{7pt}\selectfont 517 / 0.9819 / 0.0366 \\
\end{tabular}
\caption{Reconstructions from noisy meshes. Top: ground truth and noisy meshes. Bottom: our reconstructions, annotated with \# params / IoU / CD. IoU and Chamfer-$L_1$ distance are computed between each reconstruction and the clean mesh.}
\label{fig:noisy}
\end{figure}

\paragraph{Noisy mesh smoothing.}
Each body of \dash is the intersection of a small number of half-spaces, which limits the capacity of the representation to express high-frequency perturbations of the surface.
Consequently, fitting \dash to a noisy mesh yields a smoothed reconstruction.
As shown in \cref{fig:noisy}, the reconstructions from noisy meshes yield smooth surfaces in which the perturbations are eliminated, while maintaining an IoU of at least $0.982$.
Noisy meshes were generated by perturbing each ground-truth vertex along its unit normal with an independent zero-mean Gaussian offset, \(\epsilon_i\sim\mathcal{N}(0,\sigma^2)\) with $\sigma\in\{0.02, 0.06, 0.10\}$, while preserving the mesh connectivity.

\begin{figure}[t]
\centering
\setlength{\tabcolsep}{1pt}
\renewcommand{\arraystretch}{0.4}
\newlength{\caseh}\setlength{\caseh}{\dimexpr 0.20\linewidth*651/483\relax}
\begin{tabular}{@{}c@{\hspace{2pt}}ccc@{\hspace{4pt}};{2pt/2pt}@{}c@{}}
\rotatebox{90}{\makebox[\caseh][c]{\scriptsize CSG editing}} &
\includegraphics[width=0.20\linewidth]{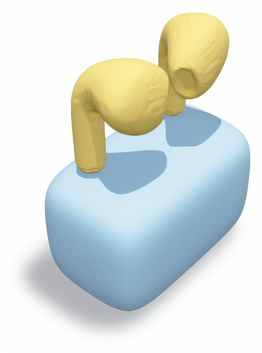} &
\includegraphics[width=0.20\linewidth]{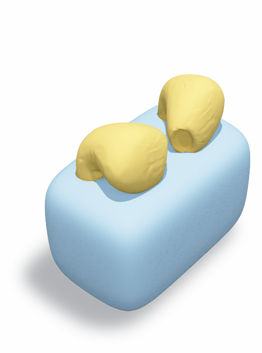} &
\includegraphics[width=0.20\linewidth]{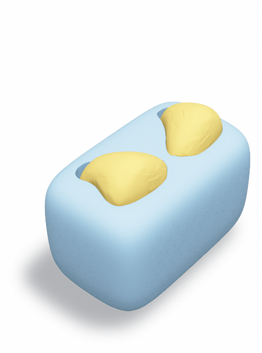} &
\hspace{5.1pt}\raisebox{17.33pt}{\includegraphics[width=0.30\linewidth]{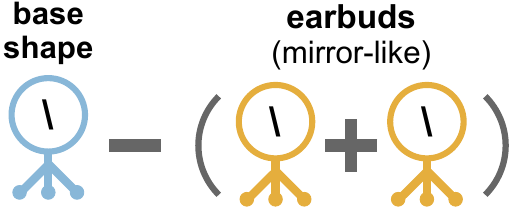}} \\[-17.78pt]
\rotatebox{90}{\makebox[\caseh][c]{\scriptsize Results}} &
\includegraphics[width=0.20\linewidth]{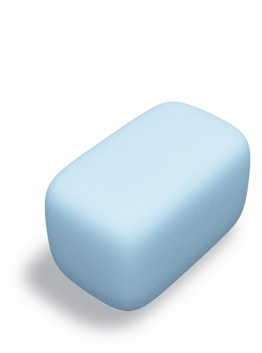} &
\includegraphics[width=0.20\linewidth]{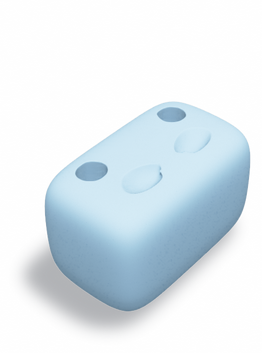} &
\includegraphics[width=0.20\linewidth]{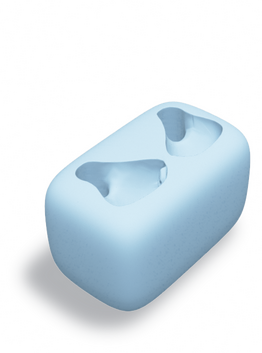} &
\hspace{5.1pt}\raisebox{6.29pt}{\includegraphics[width=0.30\linewidth]{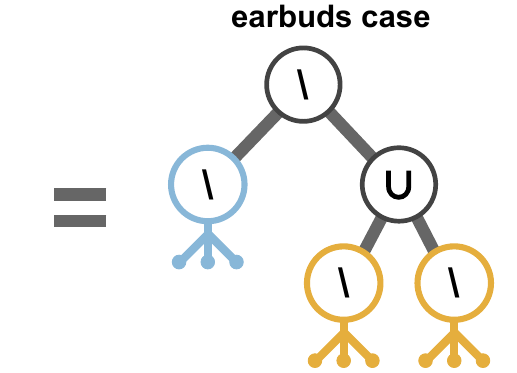}} \\
\end{tabular}
\vspace{-8pt}
\caption{CSG editing with \dash. Both the earbuds and the case are represented by \dash. Top: the earbuds inserted into the case at increasing depths. Bottom: the case obtained by subtracting the earbuds.}
\label{fig:case}
\end{figure}

\paragraph{CSG editing.}
\dash represents a shape as a CSG tree of half-spaces, so its reconstructions can be edited directly through Boolean operations on their trees.
\cref{fig:case} shows an example in which subtracting the earbuds from the case forms a cavity that holds them.
Because the earbuds are moved by translating their hyperplanes and the subtraction is evaluated directly on the trees, the cavity is updated according to the insertion depth without meshing or voxelization.
\section{Conclusion}
\label{sec:conclusion}

We presented \dash, a differentiable CSG representation of convex bodies of half-spaces, and a method that converts a mesh into a compact \dash tree.
Its topology is derived from the geometry by CD-ASV, and coarse-to-fine pruning reduces it to a few hundred parameters with only a small loss in accuracy.
On four benchmarks, the resulting models are more accurate than both primitive-based abstractions and convex decompositions while using one to two orders of magnitude fewer parameters than the latter.

The topology is fixed once it has been derived, and the subsequent optimization can only fit and simplify the tree.
A region that the decomposition discards is therefore not guaranteed to be recovered, since no body is ever added to represent it.
Future work includes revisiting the topology during the optimization so that bodies can be added where the geometry requires them.

% Despite its compactness, \dash may fail to preserve fine geometric details, since tiny residual regions are discarded during initialization and are not guaranteed to be recovered by the subsequent optimization.
% Future work includes improving the preservation of such fine geometric details.

{
    \small
    \bibliographystyle{ieeenat_fullname}
    \bibliography{main}
}

\clearpage
\setcounter{page}{1}
\maketitlesupplementary
\appendix

\section{Method Details}
\label{sec:supp_method}

This section describes the implementation of the initialization in \cref{sec:asv}, of the fitting in \cref{sec:fit}, and of the pruning stages in \cref{sec:prune}, and lists their hyperparameters. It then describes the per-part processing and states the shared-hyperplane factorization for each of its cases.

\subsection{Implementation Details}
\label{sec:supp_impl}

\paragraph{Initialization.}
CD-ASV is run with a maximum depth of $6$, and a region is decomposed further only if its residual occupies more than $2\%$ of it.
Every body is given at most $16$ hyperplanes, and the tree is built with a budget of $\max(128,\,16n)$ bodies for $n$ parts.
The budget is shared by all parts through a single queue that always expands the region leaving the largest share of its own part unexplained. A part therefore receives bodies in proportion to what it still leaves unexplained rather than a fixed share, and no part is starved by another.
The connected components of each residual and the convex bodies produced by LCD are discarded if their volume is smaller than $10^{-4}$ of the volume of the input mesh, and a region the budget never reaches is dropped.

\paragraph{Fitting.}
The initial tree is fitted for $10{,}000$ iterations, and the factorized tree is refitted for another $10{,}000$ iterations to give the final model.

\paragraph{Pruning Stage 1.}
Stage~1 runs for $8{,}000$ iterations.
During the first $400$ iterations the gates are deterministic, so that the fitted tree is not perturbed before the parsimony loss becomes active.
The weight $\lambda$ of \cref{eq:total} then rises linearly from zero to $2\times10^{-3}$ over $2{,}000$ iterations.
The Concrete temperature $T$ is annealed linearly from $1$ to $0.1$.
A deactivated hyperplane enters the smooth maximum with the value $-C=-30\tau$, a deactivated body takes the value $\beta=3$, and a body costs $w_B=60$ hyperplanes.
In addition to \cref{eq:loss} and \cref{eq:parsimony}, Stage~1 penalizes points that the model predicts as inside although the target SDF exceeds $3\sigma$.
The weights of \cref{eq:loss} are at most $\exp(-3)$ at these points, so that \cref{eq:loss} alone constrains them only weakly.

Removing hyperplanes can make a body unbounded, because an intersection of half-spaces is bounded only if its normals positively span $\mathbb{R}^3$, and the definition in \cref{sec:rep} does not require a body to be bounded.
The sign of a body in the tree is inverted by every difference node whose second operand contains the body.
An unbounded body with a positive sign extends the shape far beyond the target, whereas the effect of a body with a negative sign is confined to the body from which it is subtracted.
Every body with a positive sign therefore keeps a minimal subset $F_b$ of its hyperplanes that bounds it, and these hyperplanes are excluded from \cref{eq:parsimony}.
The subset $F_b$ is obtained by dropping the hyperplanes with the weakest gates as long as the body remains bounded.
Because the gates change during the optimization, boundedness is checked again before the tree is exported.

Stage~1 applies the parsimony loss of \cref{eq:parsimony} to each part separately,
\begin{equation}
\label{eq:supp_parsimony}
\begin{gathered}
\mathcal{L}_\textrm{par}=\frac{1}{P}\sum_{m\in\mathcal{M}}\sum_{b\in\mathcal{B}_m}Q_b\Big(\sum_{k} q_{bk}+w_B\Big),\\
\text{where}\quad\mathcal{M}=\{m \mid \mathrm{IoU}_m \ge \mathrm{IoU}_m^{0}-\delta\}.
\end{gathered}
\end{equation}
Here, $\mathcal{B}_m$ is the set of bodies of part $m$, $\mathrm{IoU}_m$ and $\mathrm{IoU}_m^{0}$ are the current IoU of part $m$ and its IoU after fitting, and $\delta=0.10$ is the maximum IoU decrease allowed for each part.
The IoU of each part is evaluated every $200$ iterations with hard gates on held-out points.
A part excluded from $\mathcal{M}$ is included again only when its IoU recovers to within $0.05$ of $\mathrm{IoU}_m^{0}$.
Every $500$ iterations the model with hard gates is recorded, and among the recorded models whose IoU is within $0.03$ of the best one we keep the one with the fewest hyperplanes.

\paragraph{Pruning Stage 2.}
A removal is kept if the IoU stays within $0.005$ of its value at the start of the round and no part loses more than $0.05$ of its coverage.
The coverage of a part is the fraction of its interior points that the model predicts as inside.
The IoU is estimated from $1.5\times10^{6}$ points sampled uniformly in the bounding box of the target enlarged by a factor of $1.8$.
Another $1.5\times10^{6}$ points are sampled over the whole domain, so that points far from the target that the model predicts as inside also reduce the IoU.
Each round ends with a refit of $2{,}000$ iterations at a learning rate of $10^{-4}$, and we perform three rounds.

\paragraph{Pruning Stage 3.}
Two hyperplanes are treated as shared if the cosine similarity of their normals is at least $0.90$ and their offsets differ by at most $0.15$.
A factorization is kept if the IoU decreases by at most $0.02$ after refitting, and a rejected factorization is attempted again with the stricter cosine similarity threshold of $0.97$.

\begin{figure*}[t]
\centering
\includegraphics[width=\linewidth]{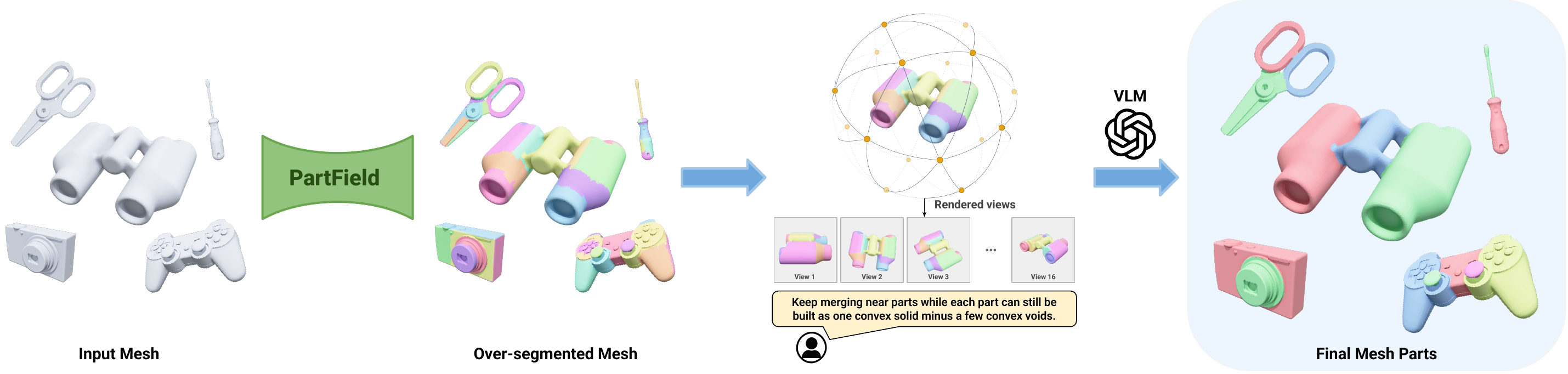}
\caption{Part merging. PartField~\cite{partfield} over-segments the input mesh into semantic parts, the over-segmented mesh is rendered from 16 viewpoints, and a vision-language model groups the parts into the semantic parts that serve as the input of CD-ASV.}
\label{fig:part_merging}
\end{figure*}

\subsection{Per-Part Processing}
\label{sec:supp_parts}

\paragraph{Part Segmentation.}
CD-ASV is applied to each semantic part of the input mesh rather than to the mesh as a whole, so a segmentation has to be chosen before the initialization.
PartField~\cite{partfield} returns a segmentation for a requested number of parts, and the number of parts a shape requires is neither known in advance nor constant across a dataset.
A fixed part count is therefore not appropriate, and choosing one per object by hand would defeat the purpose of an automatic pipeline.

\paragraph{Part Merging.}
We instead request a part count that over-segments the shape, $16$ in our experiments, and merge the resulting parts afterwards.
The over-segmented mesh is rendered from $16$ viewpoints spread evenly around the object, with one color per part, as shown in \cref{fig:part_merging}.
The renders are given to a vision-language model (VLM) together with the instruction to keep merging nearby parts while each merged part remains one convex solid minus a few convex voids, which is the form a \dash tree represents with the fewest hyperplanes.
We use GPT-5.6 Sol (OpenAI) as the VLM.
The model returns the groups, and the parts of each group are merged into a single part.
The resulting segmentation is thus adapted to each object without requiring a part count.

\begin{figure*}[t]
\centering
\includegraphics[width=0.9\linewidth]{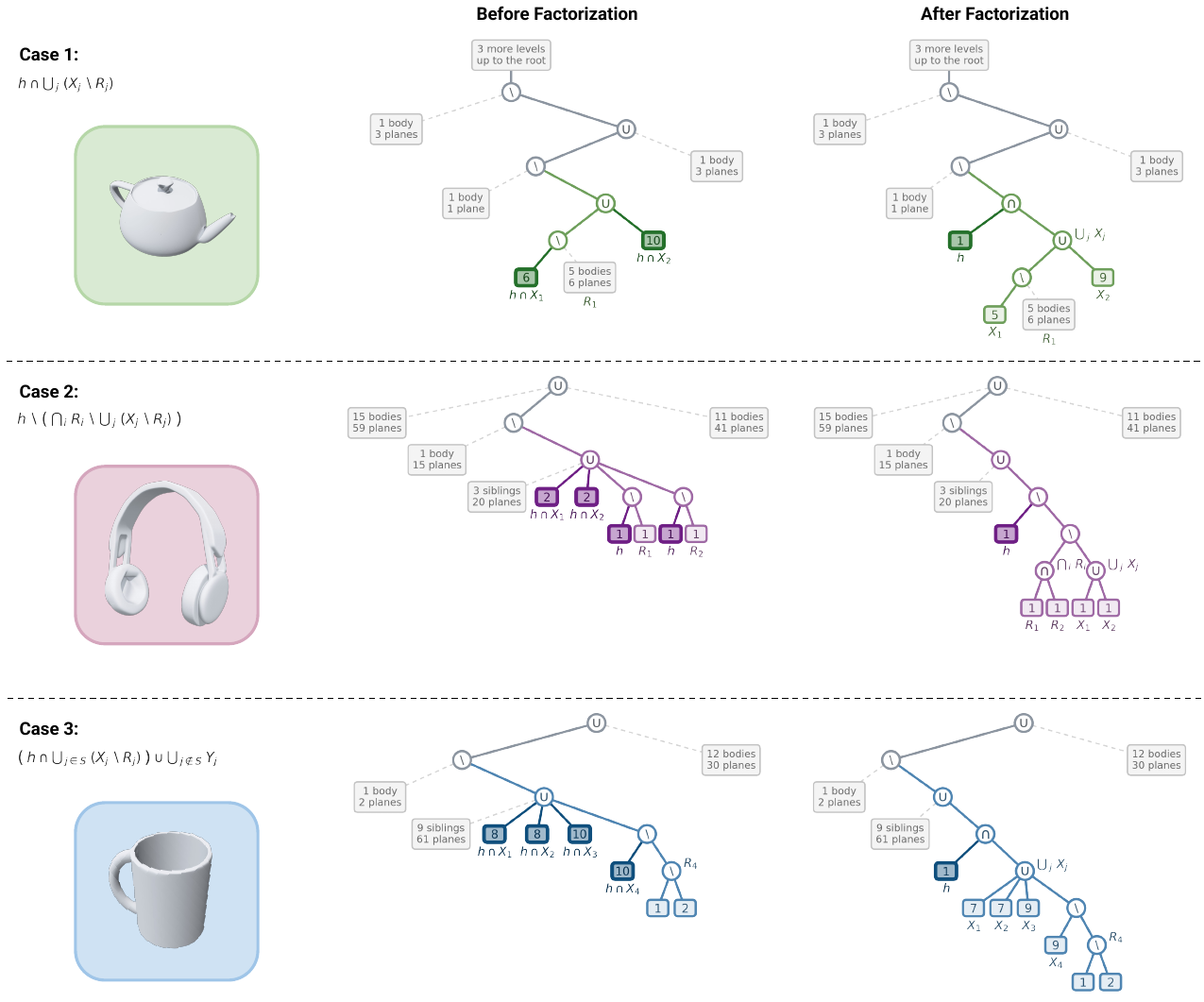}
\caption{\dash trees before and after the shared-hyperplane factorization of Stage~3, one row per case of \cref{eq:factor,eq:supp_factor_body,eq:supp_factor_subset}. Circles are operations and rounded boxes are bodies, each holding its number of hyperplanes and named by its term in the equation, and the shared half-space $h$ is in the darker tone. Grey is what the factorization leaves alone and is drawn the same in both panels.}
\label{fig:supp_factor}
\end{figure*}

\subsection{Shared-Hyperplane Factorization}
\label{sec:supp_factor}

\Cref{eq:factor} is the factorization of \cref{sec:prune}, in which every child shares the half-space $h$.
When the shared half-space forms a body $h\setminus R_i$ on its own, the bodies $i$ are factored together with the children $j$ by De Morgan's law,
\begin{equation}
\label{eq:supp_factor_body}
\begin{split}
&\textstyle\bigcup_j \big((h\cap X_j)\setminus R_j\big) \cup \textstyle\bigcup_i (h\setminus R_i)\\
&\qquad= h\setminus\big(\textstyle\bigcap_i R_i\setminus\textstyle\bigcup_j (X_j\setminus R_j)\big).
\end{split}
\end{equation}
When $h$ is shared only by a subset $S$ of the children, it is factored out of these children, and the remaining children are left unchanged,
\begin{equation}
\label{eq:supp_factor_subset}
\begin{split}
&\textstyle\bigcup_{j\in S} \big((h\cap X_j)\setminus R_j\big) \cup \textstyle\bigcup_{j\notin S} Y_j\\
&\qquad= \Big(h \cap \textstyle\bigcup_{j\in S} (X_j\setminus R_j)\Big) \cup \textstyle\bigcup_{j\notin S} Y_j,
\end{split}
\end{equation}
where $Y_j$ denotes child $j$.

\Cref{fig:supp_factor} shows one merge of each case taken from a fitted tree, with the levels above the merge drawn up to the root and everything beside it collapsed into a single box.
The three merges share $h$ among two of two, four of seven, and four of thirteen children, and in the second the shared half-space also forms a body on its own.
Several such merges usually occur in one tree, and Stage~3 applies the rewrite to each of them in turn.

\section{Experimental Details}
\subsection{Objects in the Comparison}
\label{sec:supp_objects}

\Cref{tab:supp_objects} lists the number of objects on which each method failed and the number of objects used for the averages in \cref{tab:main}.
V-HACD originally contains 61 objects, but \texttt{face-YH}, \texttt{mask}, \texttt{pinocchio\_b}, and \texttt{shark\_b} were excluded because large regions of their ground-truth surfaces are open, so their interiors are not well defined.
The failures of SuperFit and CoACD were due to runtime errors, and SuperFit also yielded NaN objective values.
MP produced either no superquadric or a degenerate reconstruction.
LCD produced convex pieces that were not closed, so their union did not define a closed volume for inside--outside classification.
Each object excluded from the averages corresponded to a failure of a single method.

\begin{table}[t]
\centering
\caption{Number of objects on which each method failed. Objects on which any method failed are excluded from the averages in \cref{tab:main}.}
\label{tab:supp_objects}
\resizebox{\linewidth}{!}{%
\begin{tabular}{l @{\hskip\tabcolsep\vrule width\arrayrulewidth\hskip\tabcolsep} rrrr}
\toprule
 & V-HACD & DexYCB & OakInk & OakInk2 \\
\midrule
Total & 57 & 21 & 95 & 106 \\
\midrule
SuperFit~\cite{superfit}       & 2 & \textbf{0} & 6 & 2 \\
MP~\cite{liu2023marching}      & \textbf{0} & 1 & 2 & 5 \\
LCD~\cite{yang2026convex}      & 1 & \textbf{0} & 3 & 1 \\
CoACD~\cite{wei2022coacd}      & 1 & \textbf{0} & \textbf{0} & \textbf{0} \\
\midrule
\dash (Ours)                   & \textbf{0} & \textbf{0} & \textbf{0} & \textbf{0} \\
\midrule
Used & 53 & 20 & 84 & 98 \\
\bottomrule
\end{tabular}%
}
\end{table}

\subsection{Thresholds of the Convex Decompositions}
\label{sec:supp_threshold}

\Cref{tab:supp_threshold} compares the convex decompositions on V-HACD for different thresholds.
The accuracy of LCD does not increase monotonically as $\epsilon$ decreases, and $\epsilon=0.03$ yields a lower IoU than $\epsilon=0.05$ with more parameters.
With a small threshold, LCD divides the shape into too many pieces, and some of them only cluster the points near a planar region of the surface.
Since these pieces are nearly flat, some regions inside the shape are not covered by the union of all pieces.
As the appropriate threshold depends on the complexity and the concavity of each object, \cref{tab:main} reports for LCD the threshold with the highest IoU for each object.
Unlike LCD, CoACD does not suffer from this problem and becomes more accurate as its threshold decreases, but its number of parameters increases accordingly.
Therefore, \cref{tab:main} uses the default threshold of $0.05$ for CoACD.
With thresholds of $0.02$ and $0.01$, CoACD exceeds the accuracy of \dash with $56$ and $100$ times as many parameters.

\begin{table}[!ht]
\centering
\caption{Convex decompositions with different thresholds on V-HACD. LCD (best) selects for each object the threshold with the highest IoU, as in \cref{tab:main}.}
\label{tab:supp_threshold}
% gray band of one row height and of the full table width, drawn at the start of the first cell of a row so
% that the cell contents and the vertical rule are drawn over it. The table is set once without the bands
% to measure its width.
\newlength{\supptabw}
\newcommand{\supptabbody}{%
\begin{tabular}{l @{\hskip\tabcolsep\vrule width\arrayrulewidth\hskip\tabcolsep} rcc}
\toprule
Method & \# params & IoU$\uparrow$ & CD$\downarrow$ \\
\midrule
\graybg SuperFit~\cite{superfit} & 192.6 & 0.9111 & 0.0846 \\
\graybg MP~\cite{liu2023marching} & 346.8 & 0.8995 & 0.0688 \\
\midrule
LCD~\cite{yang2026convex} ($\epsilon=0.10$) & 16081.3 & 0.8439 & 0.0894 \\
LCD~\cite{yang2026convex} ($\epsilon=0.05$) & 21926.0 & 0.8881 & 0.0699 \\
LCD~\cite{yang2026convex} ($\epsilon=0.03$) & 30010.2 & 0.8605 & 0.0784 \\
\graybg LCD~\cite{yang2026convex} (best) & 23930.1 & 0.9166 & 0.0550 \\
\midrule
\graybg CoACD~\cite{wei2022coacd} ($0.05$) & 15739.5 & 0.9295 & 0.0489 \\
CoACD~\cite{wei2022coacd} ($0.02$) & 31290.5 & 0.9729 & 0.0305 \\
CoACD~\cite{wei2022coacd} ($0.01$) & 55958.1 & 0.9843 & 0.0264 \\
\midrule
\graybg \dash (Ours) & 557.8 & 0.9691 & 0.0336 \\
\bottomrule
\end{tabular}}
\let\graybg\relax
\settowidth{\supptabw}{\supptabbody}
\def\graybg{\hskip-\tabcolsep\rlap{\color{gray!15}\vrule width\supptabw height\ht\strutbox depth\dp\strutbox}\hskip\tabcolsep}
\supptabbody
\end{table}

\section{Additional Results}
\label{sec:supp_qual}

\subsection{Trees and Reconstructions}
\label{sec:supp_tree_mesh}

\begin{figure}[t]
\centering
\includegraphics[width=\linewidth]{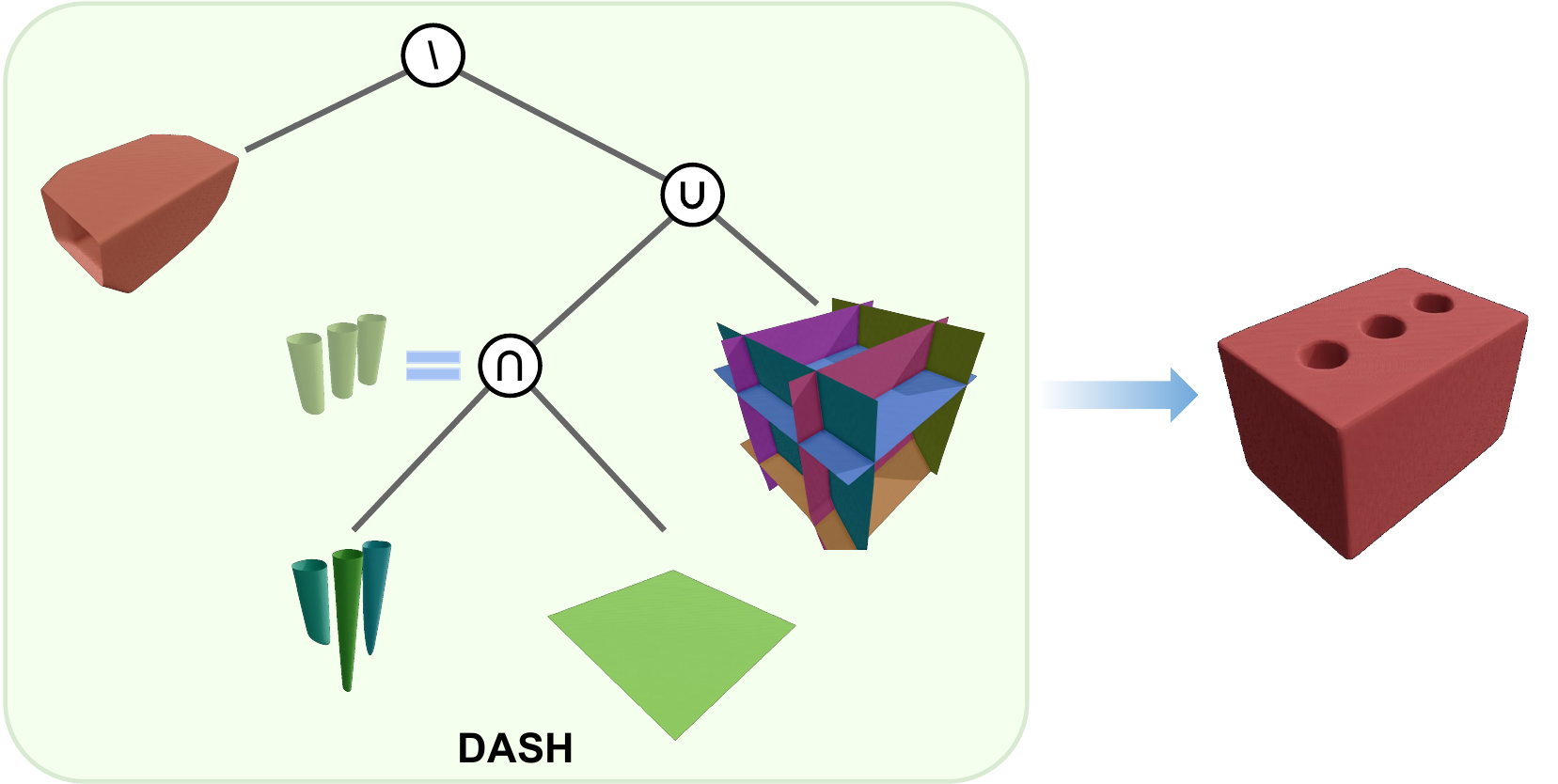}
\caption{The \dash tree of the foam brick and the shape it reconstructs. Each leaf is an intersection of half-spaces and each circle is an operation that combines them.}
\label{fig:supp_tree_mesh}
\end{figure}

\Cref{fig:supp_tree_mesh} shows the \dash tree of the foam brick together with the shape it reconstructs.
The root removes a union of voids from a single convex body, and the intersection below that union combines the three holes of the brick with a single half-space.
Each hole is a tapered body that is open at its top, and that half-space gives all three of them the same flat bottom, which is the factorization of \cref{sec:supp_factor} applied to a hyperplane the three holes share.
The leaf on the right of the union is drawn as the half-spaces that bound it rather than as the body itself.

\subsection{Reconstructions After Every Step}
\label{sec:supp_stages}

\begin{table*}[t]
\centering
\caption{Number of parameters, IoU, and Chamfer-$L_1$ after every step of our pipeline, averaged over the objects used in \cref{tab:main}. \Cref{fig:stages_plot} plots these values after the fitting and after each of the three pruning stages.}
\label{tab:supp_stages}
\resizebox{\linewidth}{!}{%
\begin{tabular}{l | rcc | rcc | rcc | rcc}
\toprule
& \multicolumn{3}{c|}{V-HACD} & \multicolumn{3}{c|}{DexYCB} & \multicolumn{3}{c|}{OakInk} & \multicolumn{3}{c}{OakInk2} \\
Step & \# params & IoU$\uparrow$ & CD$\downarrow$ & \# params & IoU$\uparrow$ & CD$\downarrow$ & \# params & IoU$\uparrow$ & CD$\downarrow$ & \# params & IoU$\uparrow$ & CD$\downarrow$ \\
\midrule
Fitting & 3656.2 & 0.9760 & 0.0307 & 3756.2 & 0.9740 & 0.0520 & 4842.3 & 0.9821 & 0.0292 & 3728.9 & 0.9441 & 0.0583 \\
Stage~1 & 851.1 & 0.9649 & 0.0342 & 932.0 & 0.9696 & 0.0350 & 859.9 & 0.9716 & 0.0298 & 874.5 & 0.9395 & 0.0328 \\
Stage~2, round 1 & 661.4 & 0.9672 & 0.0346 & 509.2 & 0.9700 & 0.0359 & 510.1 & 0.9737 & 0.0291 & 546.2 & 0.9421 & 0.0327 \\
Stage~2, round 2 & 597.0 & 0.9671 & 0.0351 & 426.8 & 0.9684 & 0.0378 & 453.6 & 0.9730 & 0.0293 & 490.7 & 0.9410 & 0.0331 \\
Stage~2, round 3 & 559.5 & 0.9664 & 0.0357 & 384.2 & 0.9671 & 0.0389 & 417.7 & 0.9720 & 0.0299 & 459.2 & 0.9397 & 0.0336 \\
Stage~3 & 557.8 & 0.9658 & 0.0351 & 378.2 & 0.9683 & 0.0386 & 413.8 & 0.9711 & 0.0314 & 448.9 & 0.9392 & 0.0336 \\
Stage~3 + refit & 557.8 & 0.9691 & 0.0336 & 378.2 & 0.9709 & 0.0379 & 413.8 & 0.9745 & 0.0306 & 448.9 & 0.9440 & 0.0330 \\
\bottomrule
\end{tabular}%
}
\end{table*}

\begin{figure*}[t]
\centering
\setlength{\tabcolsep}{1pt}
\renewcommand{\arraystretch}{0.6}
\begin{tabular}{cccccc}
\small GT & \small Fit & \small Stage~1 & \small Stage~2 & \small Stage~3 & \small Stage~3 + refit \\
\includegraphics[width=\dimexpr(\linewidth-12\tabcolsep)/6\relax]{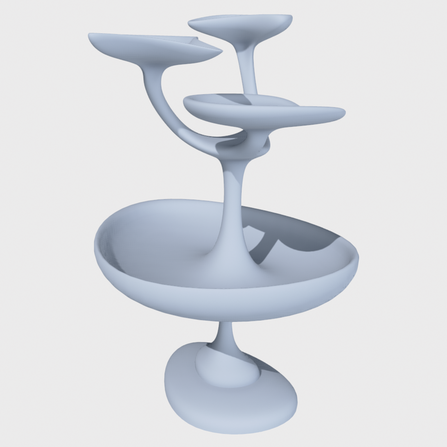} & \includegraphics[width=\dimexpr(\linewidth-12\tabcolsep)/6\relax]{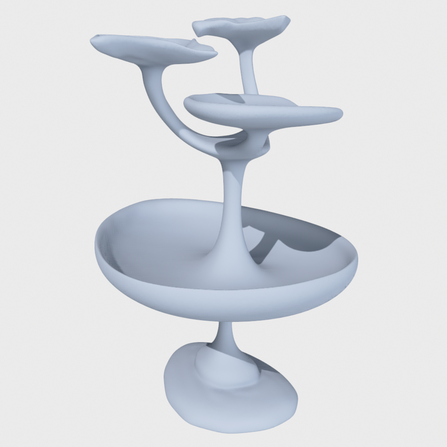} & \includegraphics[width=\dimexpr(\linewidth-12\tabcolsep)/6\relax]{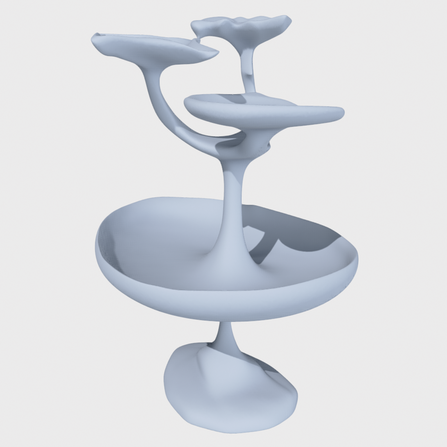} & \includegraphics[width=\dimexpr(\linewidth-12\tabcolsep)/6\relax]{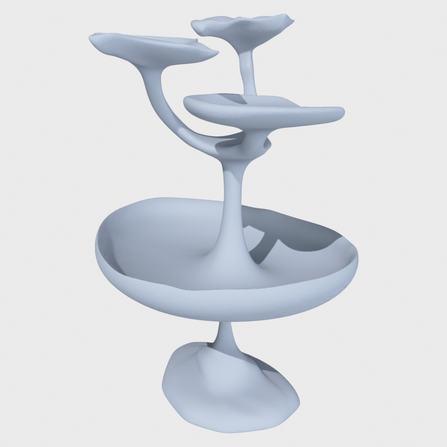} & \includegraphics[width=\dimexpr(\linewidth-12\tabcolsep)/6\relax]{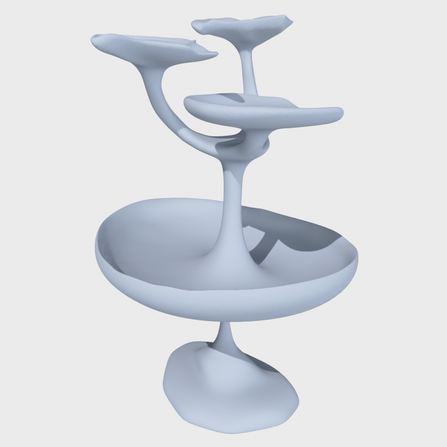} & \includegraphics[width=\dimexpr(\linewidth-12\tabcolsep)/6\relax]{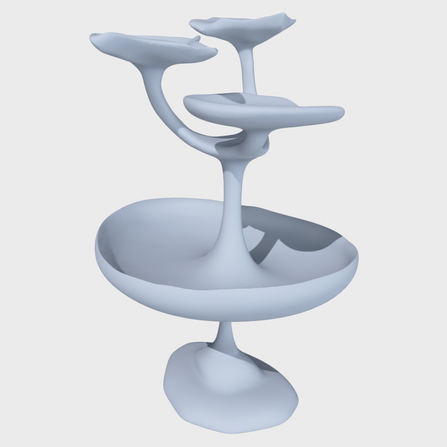} \\
\scriptsize \# params / IoU / CD & \scriptsize 6013 / 0.9643 / 0.0309 & \scriptsize 1211 / 0.9461 / 0.0343 & \scriptsize 935 / 0.9594 / 0.0315 & \scriptsize 917 / 0.9484 / 0.0341 & \scriptsize 917 / 0.9623 / 0.0311 \\[2pt]
\includegraphics[width=\dimexpr(\linewidth-12\tabcolsep)/6\relax]{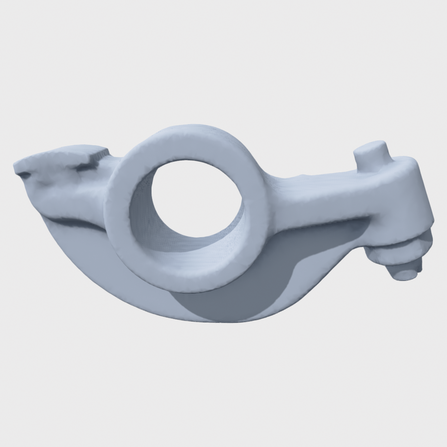} & \includegraphics[width=\dimexpr(\linewidth-12\tabcolsep)/6\relax]{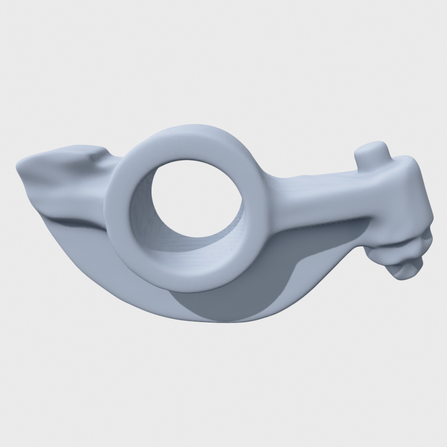} & \includegraphics[width=\dimexpr(\linewidth-12\tabcolsep)/6\relax]{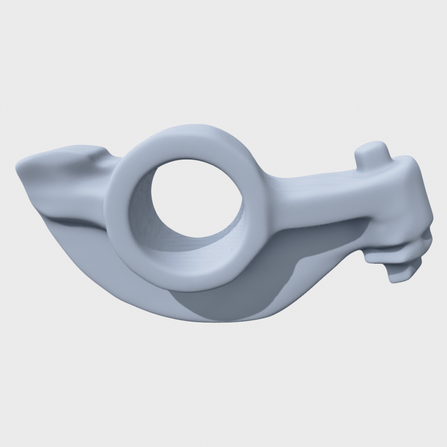} & \includegraphics[width=\dimexpr(\linewidth-12\tabcolsep)/6\relax]{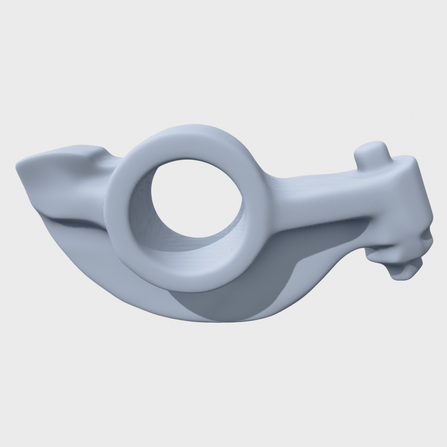} & \includegraphics[width=\dimexpr(\linewidth-12\tabcolsep)/6\relax]{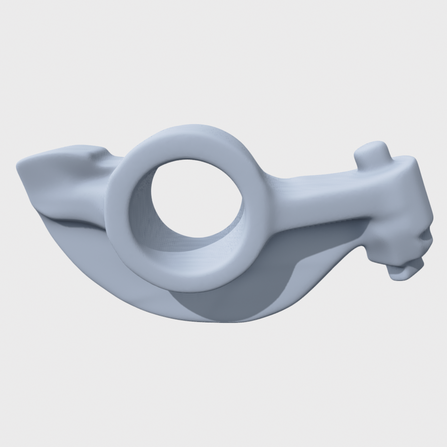} & \includegraphics[width=\dimexpr(\linewidth-12\tabcolsep)/6\relax]{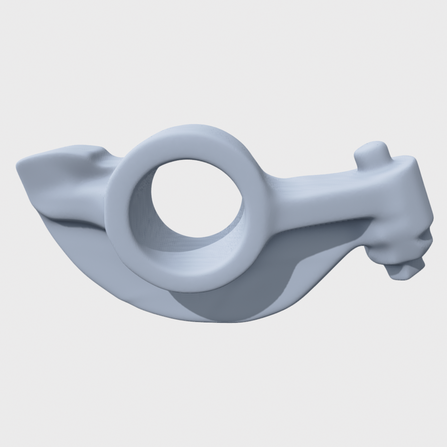} \\
\scriptsize \# params / IoU / CD & \scriptsize 4989 / 0.9870 / 0.0238 & \scriptsize 1369 / 0.9772 / 0.0268 & \scriptsize 889 / 0.9809 / 0.0256 & \scriptsize 888 / 0.9808 / 0.0257 & \scriptsize 888 / 0.9832 / 0.0249 \\[2pt]
\end{tabular}
\caption{Reconstructed results after every step of the pipeline on V-HACD.}
\label{fig:stages}
\end{figure*}

\Cref{tab:supp_stages} reports the number of parameters and the accuracy after every step of the pipeline, including each round of Stage~2 and Stage~3 before the final refit.
\Cref{fig:stages} shows the reconstructions of two objects of V-HACD after every step.

\subsection{Failure Cases}
\label{sec:supp_failure}

\begin{figure*}[t]
\centering
\setlength{\tabcolsep}{1pt}
\renewcommand{\arraystretch}{0.6}
\begin{tabular}{@{}c@{\hskip 4pt}cccccc@{}}
 & \small GT & \small After fitting & \small Final & \small GT & \small After fitting & \small Final \\
\raisebox{0.077\linewidth}{\small (a)} &
\includegraphics[width=0.155\linewidth]{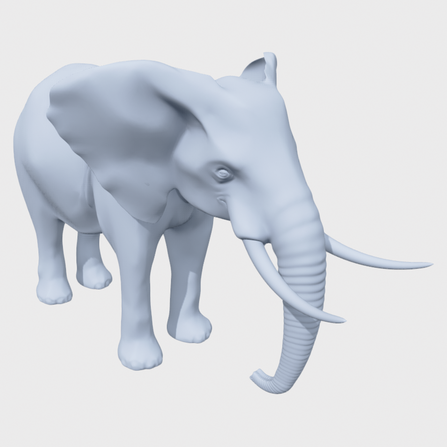} &
\includegraphics[width=0.155\linewidth]{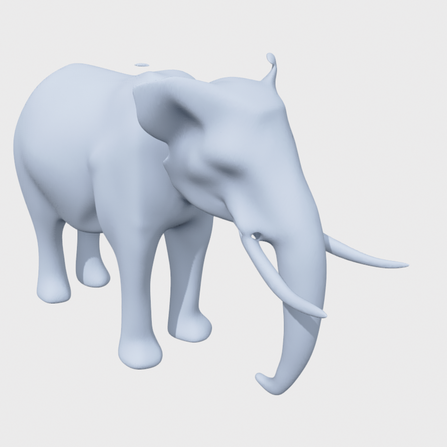} &
\includegraphics[width=0.155\linewidth]{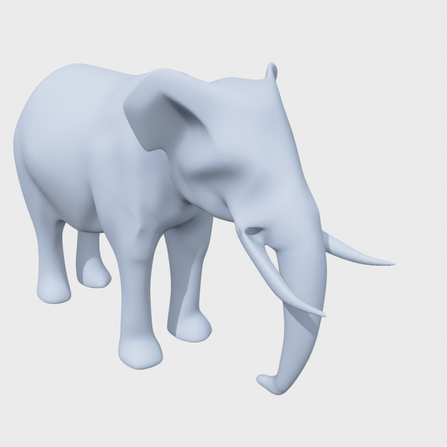} &
\includegraphics[width=0.155\linewidth]{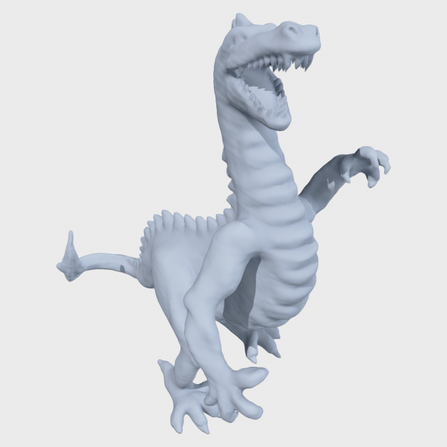} &
\includegraphics[width=0.155\linewidth]{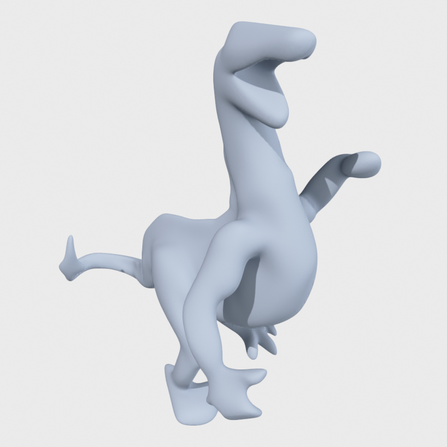} &
\includegraphics[width=0.155\linewidth]{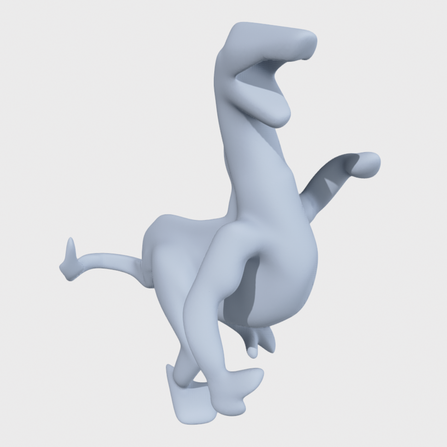} \\
 & \scriptsize \# params / IoU / CD & \scriptsize 4565 / 0.9726 / 0.0702 & \scriptsize 1079 / 0.9697 / 0.0709 & \scriptsize \# params / IoU / CD & \scriptsize 5995 / 0.9375 / 0.0340 & \scriptsize 1220 / 0.9297 / 0.0370 \\[2pt]
\raisebox{0.077\linewidth}{\small (b)} &
\includegraphics[width=0.155\linewidth]{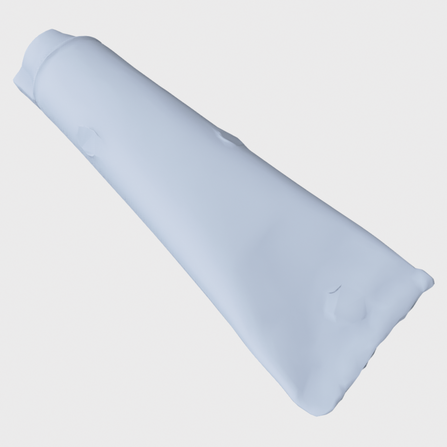} &
\includegraphics[width=0.155\linewidth]{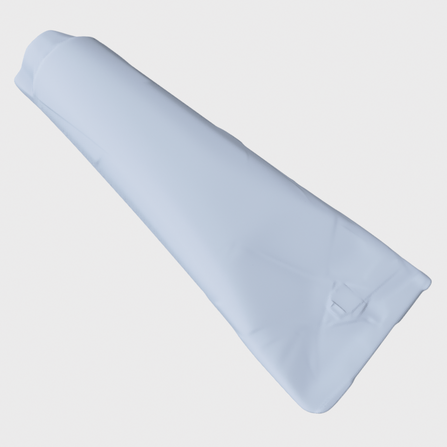} &
\includegraphics[width=0.155\linewidth]{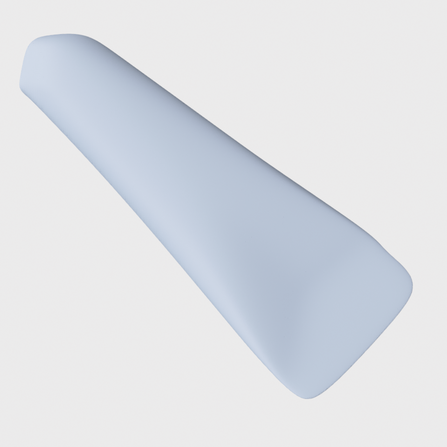} &
\includegraphics[width=0.155\linewidth]{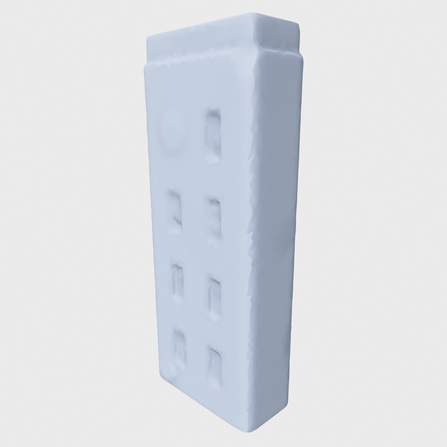} &
\includegraphics[width=0.155\linewidth]{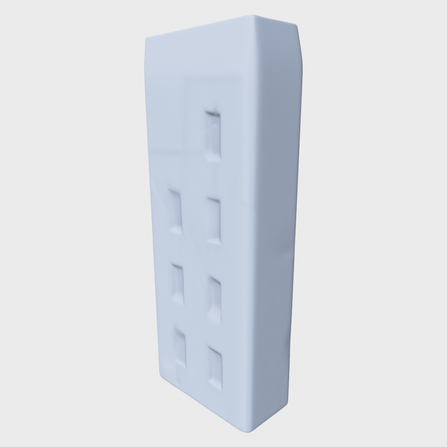} &
\includegraphics[width=0.155\linewidth]{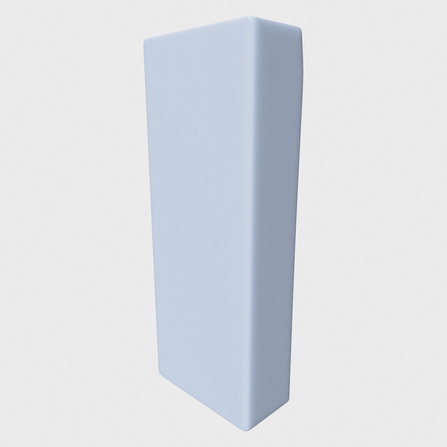} \\
 & \scriptsize \# params / IoU / CD & \scriptsize 3739 / 0.9910 / 0.0180 & \scriptsize 136 / 0.9669 / 0.0292 & \scriptsize \# params / IoU / CD & \scriptsize 2275 / 0.9931 / 0.0242 & \scriptsize 41 / 0.9715 / 0.0370 \\
\end{tabular}
\caption{Failure cases shown with the ground truth, \dash after fitting, and the final \dash of each object. (a) Objects whose fine details are lost during initialization and fitting. (b) Objects whose details are lost during pruning.}
\label{fig:supp_failure}
\end{figure*}

\Cref{fig:supp_failure} presents two types of failure.
Fine details of a shape can be lost during initialization and fitting.
The initialization approximates the shape by a limited number of convex bodies with at most 16 hyperplanes each, and a detail smaller than these convex bodies is not assigned a convex body of its own.
The fitting adjusts the hyperplanes of the existing convex bodies but does not introduce new convex bodies.
Details reconstructed by the fitted tree can also be lost during pruning.
Pruning removes hyperplanes and convex bodies whose removal has little effect on the accuracy, so a detail of small volume can be removed even if it is visually distinct.
Since every stage after fitting only reduces the tree and refits its parameters, a detail lost at one stage can remain lost in the subsequent stages.

\subsection{Additional Qualitative Results}

\Cref{fig:supp_qual_vhacd,fig:supp_qual_dexycb,fig:supp_qual_oakink,fig:supp_qual_oakink2} show additional qualitative comparisons on V-HACD~\cite{mamou2016volumetric}, DexYCB~\cite{chao2021dexycb}, OakInk~\cite{oakink}, and OakInk2~\cite{oakink2}.

% generated by experiments/compare/make_supp_qual.py
\newlength{\sqlab}\settowidth{\sqlab}{\footnotesize SuperFit~\cite{superfit}}\addtolength{\sqlab}{3pt}
\newlength{\sqh}\newsavebox{\sqimg}\newsavebox{\sqtxt}
\newcommand{\sqrow}[1]{\raisebox{0.5\sqh}{\makebox[\sqlab]{\footnotesize #1}}}
\newcommand{\sqgt}[3]{\hbox to \dimexpr\sqh*#3/800\relax{\hss\includegraphics[height=\sqh]{fig/compare_supp/#1/#2_GT.png}\hss}}
\newcommand{\sqcell}[5]{\sbox{\sqimg}{\hbox to \dimexpr\sqh*#5/800\relax{\hss\includegraphics[height=\sqh]{fig/compare_supp/#1/#2_#3.png}\hss}}%
\sbox{\sqtxt}{\scriptsize #4}\ifdim\wd\sqtxt>\wd\sqimg\errmessage{supp qualitative: #4 is wider than its cell}\fi
\vtop{\hbox{\usebox{\sqimg}}\nointerlineskip\hbox to \wd\sqimg{\hss\usebox{\sqtxt}\hss}}}

\newpage

\begin{figure*}[t]
\centering
\setlength{\tabcolsep}{0pt}
\renewcommand{\arraystretch}{1}
\setlength{\sqh}{\dimexpr(\linewidth-\sqlab)*800/9857\relax}
\begin{tabular}{@{}cccccccccccccccc@{}}
\sqrow{SuperFit~\cite{superfit}} & \sqcell{v-hacd}{elephant}{SuperFit}{209}{807} & \sqcell{v-hacd}{fish}{SuperFit}{239}{695} & \sqcell{v-hacd}{genus3}{SuperFit}{194}{808} & \sqcell{v-hacd}{greek_sculpture}{SuperFit}{74}{433} & \sqcell{v-hacd}{test2}{SuperFit}{179}{748} & \sqcell{v-hacd}{monk}{SuperFit}{59}{433} & \sqcell{v-hacd}{cup}{SuperFit}{224}{807} & \sqcell{v-hacd}{rabbit}{SuperFit}{194}{433} & \sqcell{v-hacd}{octopus}{SuperFit}{239}{807} & \sqcell{v-hacd}{eight}{SuperFit}{119}{455} & \sqcell{v-hacd}{bunny}{SuperFit}{314}{656} & \sqcell{v-hacd}{helmet}{SuperFit}{104}{808} & \sqcell{v-hacd}{chair}{SuperFit}{194}{364} & \sqcell{v-hacd}{hornbug}{SuperFit}{14}{808} & \sqcell{v-hacd}{deer_bound}{SuperFit}{74}{795} \\[4pt]
\sqrow{MP~\cite{liu2023marching}} & \sqcell{v-hacd}{elephant}{MP}{385}{807} & \sqcell{v-hacd}{fish}{MP}{198}{695} & \sqcell{v-hacd}{genus3}{MP}{572}{808} & \sqcell{v-hacd}{greek_sculpture}{MP}{363}{433} & \sqcell{v-hacd}{test2}{MP}{473}{748} & \sqcell{v-hacd}{monk}{MP}{253}{433} & \sqcell{v-hacd}{cup}{MP}{561}{807} & \sqcell{v-hacd}{rabbit}{MP}{220}{433} & \sqcell{v-hacd}{octopus}{MP}{308}{807} & \sqcell{v-hacd}{eight}{MP}{165}{455} & \sqcell{v-hacd}{bunny}{MP}{528}{656} & \sqcell{v-hacd}{helmet}{MP}{440}{808} & \sqcell{v-hacd}{chair}{MP}{649}{364} & \sqcell{v-hacd}{hornbug}{MP}{638}{808} & \sqcell{v-hacd}{deer_bound}{MP}{209}{795} \\[4pt]
\sqrow{LCD~\cite{yang2026convex}} & \sqcell{v-hacd}{elephant}{LCD}{60759}{807} & \sqcell{v-hacd}{fish}{LCD}{18876}{695} & \sqcell{v-hacd}{genus3}{LCD}{47475}{808} & \sqcell{v-hacd}{greek_sculpture}{LCD}{21759}{433} & \sqcell{v-hacd}{test2}{LCD}{3876}{748} & \sqcell{v-hacd}{monk}{LCD}{12474}{433} & \sqcell{v-hacd}{cup}{LCD}{23850}{807} & \sqcell{v-hacd}{rabbit}{LCD}{40830}{433} & \sqcell{v-hacd}{octopus}{LCD}{52167}{807} & \sqcell{v-hacd}{eight}{LCD}{17031}{455} & \sqcell{v-hacd}{bunny}{LCD}{19734}{656} & \sqcell{v-hacd}{helmet}{LCD}{15483}{808} & \sqcell{v-hacd}{chair}{LCD}{5523}{364} & \sqcell{v-hacd}{hornbug}{LCD}{15033}{808} & \sqcell{v-hacd}{deer_bound}{LCD}{10197}{795} \\[4pt]
\sqrow{CoACD~\cite{wei2022coacd}} & \sqcell{v-hacd}{elephant}{CoACD}{49689}{807} & \sqcell{v-hacd}{fish}{CoACD}{12096}{695} & \sqcell{v-hacd}{genus3}{CoACD}{19725}{808} & \sqcell{v-hacd}{greek_sculpture}{CoACD}{26325}{433} & \sqcell{v-hacd}{test2}{CoACD}{453}{748} & \sqcell{v-hacd}{monk}{CoACD}{16062}{433} & \sqcell{v-hacd}{cup}{CoACD}{13482}{807} & \sqcell{v-hacd}{rabbit}{CoACD}{38049}{433} & \sqcell{v-hacd}{octopus}{CoACD}{32619}{807} & \sqcell{v-hacd}{eight}{CoACD}{3690}{455} & \sqcell{v-hacd}{bunny}{CoACD}{32172}{656} & \sqcell{v-hacd}{helmet}{CoACD}{3156}{808} & \sqcell{v-hacd}{chair}{CoACD}{1071}{364} & \sqcell{v-hacd}{hornbug}{CoACD}{5091}{808} & \sqcell{v-hacd}{deer_bound}{CoACD}{2376}{795} \\[4pt]
\sqrow{\begin{tabular}{@{}c@{}}\dash\\(Ours)\end{tabular}} & \sqcell{v-hacd}{elephant}{DASH}{1079}{807} & \sqcell{v-hacd}{fish}{DASH}{243}{695} & \sqcell{v-hacd}{genus3}{DASH}{467}{808} & \sqcell{v-hacd}{greek_sculpture}{DASH}{777}{433} & \sqcell{v-hacd}{test2}{DASH}{83}{748} & \sqcell{v-hacd}{monk}{DASH}{846}{433} & \sqcell{v-hacd}{cup}{DASH}{601}{807} & \sqcell{v-hacd}{rabbit}{DASH}{508}{433} & \sqcell{v-hacd}{octopus}{DASH}{2068}{807} & \sqcell{v-hacd}{eight}{DASH}{473}{455} & \sqcell{v-hacd}{bunny}{DASH}{646}{656} & \sqcell{v-hacd}{helmet}{DASH}{145}{808} & \sqcell{v-hacd}{chair}{DASH}{602}{364} & \sqcell{v-hacd}{hornbug}{DASH}{2586}{808} & \sqcell{v-hacd}{deer_bound}{DASH}{1472}{795} \\[4pt]
\sqrow{GT} & \sqgt{v-hacd}{elephant}{807} & \sqgt{v-hacd}{fish}{695} & \sqgt{v-hacd}{genus3}{808} & \sqgt{v-hacd}{greek_sculpture}{433} & \sqgt{v-hacd}{test2}{748} & \sqgt{v-hacd}{monk}{433} & \sqgt{v-hacd}{cup}{807} & \sqgt{v-hacd}{rabbit}{433} & \sqgt{v-hacd}{octopus}{807} & \sqgt{v-hacd}{eight}{455} & \sqgt{v-hacd}{bunny}{656} & \sqgt{v-hacd}{helmet}{808} & \sqgt{v-hacd}{chair}{364} & \sqgt{v-hacd}{hornbug}{808} & \sqgt{v-hacd}{deer_bound}{795} \\
\end{tabular}
\caption{Additional qualitative comparison on V-HACD~\cite{mamou2016volumetric}. The number below each result is the number of parameters.}
\label{fig:supp_qual_vhacd}
\end{figure*}

\begin{figure*}[t]
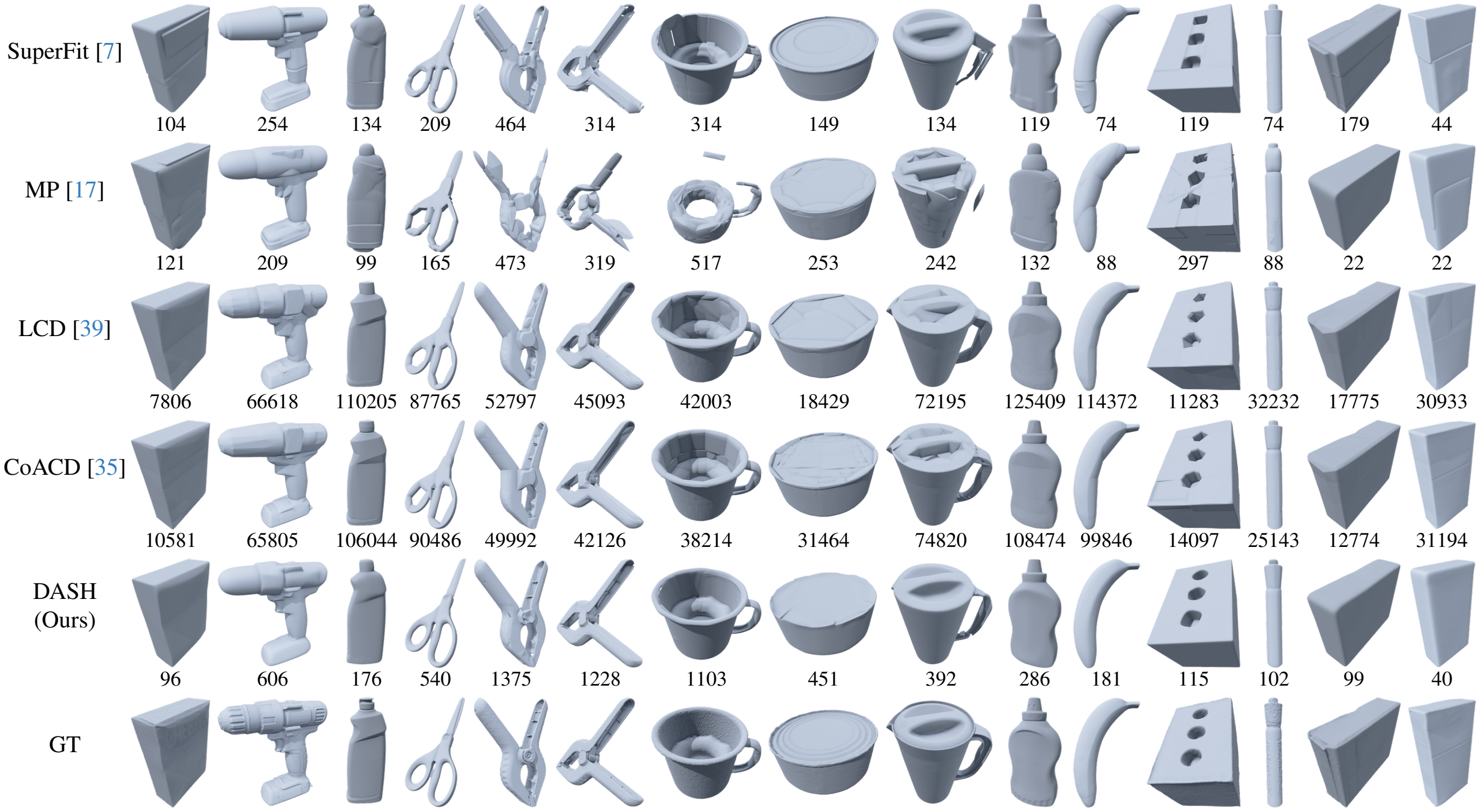

\centering
\setlength{\tabcolsep}{0pt}
\renewcommand{\arraystretch}{1}
\setlength{\sqh}{\dimexpr(\linewidth-\sqlab)*800/9312\relax}
\begin{tabular}{@{}cccccccccccccccc@{}}
\sqrow{SuperFit~\cite{superfit}} & \sqcell{dexycb}{dex_003_cracker_box}{SuperFit}{104}{598} & \sqcell{dexycb}{dex_035_power_drill}{SuperFit}{254}{807} & \sqcell{dexycb}{dex_021_bleach_cleanser}{SuperFit}{134}{483} & \sqcell{dexycb}{dex_037_scissors}{SuperFit}{209}{469} & \sqcell{dexycb}{dex_051_large_clamp}{SuperFit}{464}{572} & \sqcell{dexycb}{dex_052_extra_large_clamp}{SuperFit}{314}{655} & \sqcell{dexycb}{dex_025_mug}{SuperFit}{314}{808} & \sqcell{dexycb}{dex_007_tuna_fish_can}{SuperFit}{149}{808} & \sqcell{dexycb}{dex_019_pitcher_base}{SuperFit}{134}{808} & \sqcell{dexycb}{dex_006_mustard_bottle}{SuperFit}{119}{483} & \sqcell{dexycb}{dex_011_banana}{SuperFit}{74}{506} & \sqcell{dexycb}{dex_061_foam_brick}{SuperFit}{119}{694} & \sqcell{dexycb}{dex_040_large_marker}{SuperFit}{74}{409} & \sqcell{dexycb}{dex_009_gelatin_box}{SuperFit}{179}{696} & \sqcell{dexycb}{dex_004_sugar_box}{SuperFit}{44}{516} \\[4pt]
\sqrow{MP~\cite{liu2023marching}} & \sqcell{dexycb}{dex_003_cracker_box}{MP}{121}{598} & \sqcell{dexycb}{dex_035_power_drill}{MP}{209}{807} & \sqcell{dexycb}{dex_021_bleach_cleanser}{MP}{99}{483} & \sqcell{dexycb}{dex_037_scissors}{MP}{165}{469} & \sqcell{dexycb}{dex_051_large_clamp}{MP}{473}{572} & \sqcell{dexycb}{dex_052_extra_large_clamp}{MP}{319}{655} & \sqcell{dexycb}{dex_025_mug}{MP}{517}{808} & \sqcell{dexycb}{dex_007_tuna_fish_can}{MP}{253}{808} & \sqcell{dexycb}{dex_019_pitcher_base}{MP}{242}{808} & \sqcell{dexycb}{dex_006_mustard_bottle}{MP}{132}{483} & \sqcell{dexycb}{dex_011_banana}{MP}{88}{506} & \sqcell{dexycb}{dex_061_foam_brick}{MP}{297}{694} & \sqcell{dexycb}{dex_040_large_marker}{MP}{88}{409} & \sqcell{dexycb}{dex_009_gelatin_box}{MP}{22}{696} & \sqcell{dexycb}{dex_004_sugar_box}{MP}{22}{516} \\[4pt]
\sqrow{LCD~\cite{yang2026convex}} & \sqcell{dexycb}{dex_003_cracker_box}{LCD}{7806}{598} & \sqcell{dexycb}{dex_035_power_drill}{LCD}{66618}{807} & \sqcell{dexycb}{dex_021_bleach_cleanser}{LCD}{110205}{483} & \sqcell{dexycb}{dex_037_scissors}{LCD}{87765}{469} & \sqcell{dexycb}{dex_051_large_clamp}{LCD}{52797}{572} & \sqcell{dexycb}{dex_052_extra_large_clamp}{LCD}{45093}{655} & \sqcell{dexycb}{dex_025_mug}{LCD}{42003}{808} & \sqcell{dexycb}{dex_007_tuna_fish_can}{LCD}{18429}{808} & \sqcell{dexycb}{dex_019_pitcher_base}{LCD}{72195}{808} & \sqcell{dexycb}{dex_006_mustard_bottle}{LCD}{125409}{483} & \sqcell{dexycb}{dex_011_banana}{LCD}{114372}{506} & \sqcell{dexycb}{dex_061_foam_brick}{LCD}{11283}{694} & \sqcell{dexycb}{dex_040_large_marker}{LCD}{32232}{409} & \sqcell{dexycb}{dex_009_gelatin_box}{LCD}{17775}{696} & \sqcell{dexycb}{dex_004_sugar_box}{LCD}{30933}{516} \\[4pt]
\sqrow{CoACD~\cite{wei2022coacd}} & \sqcell{dexycb}{dex_003_cracker_box}{CoACD}{10581}{598} & \sqcell{dexycb}{dex_035_power_drill}{CoACD}{65805}{807} & \sqcell{dexycb}{dex_021_bleach_cleanser}{CoACD}{106044}{483} & \sqcell{dexycb}{dex_037_scissors}{CoACD}{90486}{469} & \sqcell{dexycb}{dex_051_large_clamp}{CoACD}{49992}{572} & \sqcell{dexycb}{dex_052_extra_large_clamp}{CoACD}{42126}{655} & \sqcell{dexycb}{dex_025_mug}{CoACD}{38214}{808} & \sqcell{dexycb}{dex_007_tuna_fish_can}{CoACD}{31464}{808} & \sqcell{dexycb}{dex_019_pitcher_base}{CoACD}{74820}{808} & \sqcell{dexycb}{dex_006_mustard_bottle}{CoACD}{108474}{483} & \sqcell{dexycb}{dex_011_banana}{CoACD}{99846}{506} & \sqcell{dexycb}{dex_061_foam_brick}{CoACD}{14097}{694} & \sqcell{dexycb}{dex_040_large_marker}{CoACD}{25143}{409} & \sqcell{dexycb}{dex_009_gelatin_box}{CoACD}{12774}{696} & \sqcell{dexycb}{dex_004_sugar_box}{CoACD}{31194}{516} \\[4pt]
\sqrow{\begin{tabular}{@{}c@{}}\dash\\(Ours)\end{tabular}} & \sqcell{dexycb}{dex_003_cracker_box}{DASH}{96}{598} & \sqcell{dexycb}{dex_035_power_drill}{DASH}{606}{807} & \sqcell{dexycb}{dex_021_bleach_cleanser}{DASH}{176}{483} & \sqcell{dexycb}{dex_037_scissors}{DASH}{540}{469} & \sqcell{dexycb}{dex_051_large_clamp}{DASH}{1375}{572} & \sqcell{dexycb}{dex_052_extra_large_clamp}{DASH}{1228}{655} & \sqcell{dexycb}{dex_025_mug}{DASH}{1103}{808} & \sqcell{dexycb}{dex_007_tuna_fish_can}{DASH}{451}{808} & \sqcell{dexycb}{dex_019_pitcher_base}{DASH}{392}{808} & \sqcell{dexycb}{dex_006_mustard_bottle}{DASH}{286}{483} & \sqcell{dexycb}{dex_011_banana}{DASH}{181}{506} & \sqcell{dexycb}{dex_061_foam_brick}{DASH}{115}{694} & \sqcell{dexycb}{dex_040_large_marker}{DASH}{102}{409} & \sqcell{dexycb}{dex_009_gelatin_box}{DASH}{99}{696} & \sqcell{dexycb}{dex_004_sugar_box}{DASH}{40}{516} \\[4pt]
\sqrow{GT} & \sqgt{dexycb}{dex_003_cracker_box}{598} & \sqgt{dexycb}{dex_035_power_drill}{807} & \sqgt{dexycb}{dex_021_bleach_cleanser}{483} & \sqgt{dexycb}{dex_037_scissors}{469} & \sqgt{dexycb}{dex_051_large_clamp}{572} & \sqgt{dexycb}{dex_052_extra_large_clamp}{655} & \sqgt{dexycb}{dex_025_mug}{808} & \sqgt{dexycb}{dex_007_tuna_fish_can}{808} & \sqgt{dexycb}{dex_019_pitcher_base}{808} & \sqgt{dexycb}{dex_006_mustard_bottle}{483} & \sqgt{dexycb}{dex_011_banana}{506} & \sqgt{dexycb}{dex_061_foam_brick}{694} & \sqgt{dexycb}{dex_040_large_marker}{409} & \sqgt{dexycb}{dex_009_gelatin_box}{696} & \sqgt{dexycb}{dex_004_sugar_box}{516} \\
\end{tabular}
\caption{Additional qualitative comparison on DexYCB~\cite{chao2021dexycb}. The number below each result is the number of parameters.}
\label{fig:supp_qual_dexycb}
\end{figure*}

\begin{figure*}[t]
\centering
\setlength{\tabcolsep}{0pt}
\renewcommand{\arraystretch}{1}
\setlength{\sqh}{\dimexpr(\linewidth-\sqlab)*800/9981\relax}
\begin{tabular}{@{}cccccccccccccc@{}}
\sqrow{SuperFit~\cite{superfit}} & \sqcell{oakink}{dispenser1}{SuperFit}{149}{439} & \sqcell{oakink}{knife_s001}{SuperFit}{59}{775} & \sqcell{oakink}{mug_s006}{SuperFit}{284}{688} & \sqcell{oakink}{mug_s010}{SuperFit}{179}{809} & \sqcell{oakink}{nikon_d610_camera}{SuperFit}{284}{809} & \sqcell{oakink}{mug_s004}{SuperFit}{179}{808} & \sqcell{oakink}{mug_s011}{SuperFit}{179}{808} & \sqcell{oakink}{025_mug}{SuperFit}{329}{807} & \sqcell{oakink}{mug_s001}{SuperFit}{74}{808} & \sqcell{oakink}{mug_s022}{SuperFit}{74}{808} & \sqcell{oakink}{mug_s015}{SuperFit}{209}{807} & \sqcell{oakink}{contactpose_eyeglasses}{SuperFit}{299}{807} & \sqcell{oakink}{contactpose_bowl}{SuperFit}{74}{808} \\[4pt]
\sqrow{MP~\cite{liu2023marching}} & \sqcell{oakink}{dispenser1}{MP}{176}{439} & \sqcell{oakink}{knife_s001}{MP}{66}{775} & \sqcell{oakink}{mug_s006}{MP}{2035}{688} & \sqcell{oakink}{mug_s010}{MP}{715}{809} & \sqcell{oakink}{nikon_d610_camera}{MP}{528}{809} & \sqcell{oakink}{mug_s004}{MP}{1122}{808} & \sqcell{oakink}{mug_s011}{MP}{1155}{808} & \sqcell{oakink}{025_mug}{MP}{1232}{807} & \sqcell{oakink}{mug_s001}{MP}{979}{808} & \sqcell{oakink}{mug_s022}{MP}{1375}{808} & \sqcell{oakink}{mug_s015}{MP}{1265}{807} & \sqcell{oakink}{contactpose_eyeglasses}{MP}{198}{807} & \sqcell{oakink}{contactpose_bowl}{MP}{814}{808} \\[4pt]
\sqrow{LCD~\cite{yang2026convex}} & \sqcell{oakink}{dispenser1}{LCD}{52269}{439} & \sqcell{oakink}{knife_s001}{LCD}{32430}{775} & \sqcell{oakink}{mug_s006}{LCD}{54249}{688} & \sqcell{oakink}{mug_s010}{LCD}{72132}{809} & \sqcell{oakink}{nikon_d610_camera}{LCD}{144045}{809} & \sqcell{oakink}{mug_s004}{LCD}{65400}{808} & \sqcell{oakink}{mug_s011}{LCD}{158334}{808} & \sqcell{oakink}{025_mug}{LCD}{23685}{807} & \sqcell{oakink}{mug_s001}{LCD}{72060}{808} & \sqcell{oakink}{mug_s022}{LCD}{86937}{808} & \sqcell{oakink}{mug_s015}{LCD}{157938}{807} & \sqcell{oakink}{contactpose_eyeglasses}{LCD}{31779}{807} & \sqcell{oakink}{contactpose_bowl}{LCD}{37272}{808} \\[4pt]
\sqrow{CoACD~\cite{wei2022coacd}} & \sqcell{oakink}{dispenser1}{CoACD}{43497}{439} & \sqcell{oakink}{knife_s001}{CoACD}{15579}{775} & \sqcell{oakink}{mug_s006}{CoACD}{44799}{688} & \sqcell{oakink}{mug_s010}{CoACD}{55914}{809} & \sqcell{oakink}{nikon_d610_camera}{CoACD}{124716}{809} & \sqcell{oakink}{mug_s004}{CoACD}{61755}{808} & \sqcell{oakink}{mug_s011}{CoACD}{109065}{808} & \sqcell{oakink}{025_mug}{CoACD}{14322}{807} & \sqcell{oakink}{mug_s001}{CoACD}{64959}{808} & \sqcell{oakink}{mug_s022}{CoACD}{48123}{808} & \sqcell{oakink}{mug_s015}{CoACD}{96957}{807} & \sqcell{oakink}{contactpose_eyeglasses}{CoACD}{26175}{807} & \sqcell{oakink}{contactpose_bowl}{CoACD}{17532}{808} \\[4pt]
\sqrow{\begin{tabular}{@{}c@{}}\dash\\(Ours)\end{tabular}} & \sqcell{oakink}{dispenser1}{DASH}{151}{439} & \sqcell{oakink}{knife_s001}{DASH}{471}{775} & \sqcell{oakink}{mug_s006}{DASH}{588}{688} & \sqcell{oakink}{mug_s010}{DASH}{519}{809} & \sqcell{oakink}{nikon_d610_camera}{DASH}{582}{809} & \sqcell{oakink}{mug_s004}{DASH}{1150}{808} & \sqcell{oakink}{mug_s011}{DASH}{1047}{808} & \sqcell{oakink}{025_mug}{DASH}{882}{807} & \sqcell{oakink}{mug_s001}{DASH}{806}{808} & \sqcell{oakink}{mug_s022}{DASH}{790}{808} & \sqcell{oakink}{mug_s015}{DASH}{774}{807} & \sqcell{oakink}{contactpose_eyeglasses}{DASH}{773}{807} & \sqcell{oakink}{contactpose_bowl}{DASH}{733}{808} \\[4pt]
\sqrow{GT} & \sqgt{oakink}{dispenser1}{439} & \sqgt{oakink}{knife_s001}{775} & \sqgt{oakink}{mug_s006}{688} & \sqgt{oakink}{mug_s010}{809} & \sqgt{oakink}{nikon_d610_camera}{809} & \sqgt{oakink}{mug_s004}{808} & \sqgt{oakink}{mug_s011}{808} & \sqgt{oakink}{025_mug}{807} & \sqgt{oakink}{mug_s001}{808} & \sqgt{oakink}{mug_s022}{808} & \sqgt{oakink}{mug_s015}{807} & \sqgt{oakink}{contactpose_eyeglasses}{807} & \sqgt{oakink}{contactpose_bowl}{808} \\
\end{tabular}
\\[4pt]
\setlength{\sqh}{\dimexpr(\linewidth-\sqlab)*800/8829\relax}
\begin{tabular}{@{}cccccccccccccc@{}}
\sqrow{SuperFit~\cite{superfit}} & \sqcell{oakink}{fuji_instax_camera}{SuperFit}{239}{694} & \sqcell{oakink}{contactpose_utah_teapot}{SuperFit}{209}{808} & \sqcell{oakink}{contactpose_gamecontroller}{SuperFit}{254}{808} & \sqcell{oakink}{mug_s005}{SuperFit}{134}{672} & \sqcell{oakink}{mug_s014}{SuperFit}{239}{808} & \sqcell{oakink}{mug_s002}{SuperFit}{179}{809} & \sqcell{oakink}{stanley_pincer_large}{SuperFit}{209}{388} & \sqcell{oakink}{mug_s013}{SuperFit}{134}{808} & \sqcell{oakink}{mug_s024}{SuperFit}{104}{808} & \sqcell{oakink}{mug_s018}{SuperFit}{89}{808} & \sqcell{oakink}{037_scissors}{SuperFit}{134}{388} & \sqcell{oakink}{contactpose_cup}{SuperFit}{89}{642} & \sqcell{oakink}{bottle27}{SuperFit}{149}{388} \\[4pt]
\sqrow{MP~\cite{liu2023marching}} & \sqcell{oakink}{fuji_instax_camera}{MP}{517}{694} & \sqcell{oakink}{contactpose_utah_teapot}{MP}{286}{808} & \sqcell{oakink}{contactpose_gamecontroller}{MP}{242}{808} & \sqcell{oakink}{mug_s005}{MP}{1342}{672} & \sqcell{oakink}{mug_s014}{MP}{770}{808} & \sqcell{oakink}{mug_s002}{MP}{715}{809} & \sqcell{oakink}{stanley_pincer_large}{MP}{176}{388} & \sqcell{oakink}{mug_s013}{MP}{880}{808} & \sqcell{oakink}{mug_s024}{MP}{924}{808} & \sqcell{oakink}{mug_s018}{MP}{1012}{808} & \sqcell{oakink}{037_scissors}{MP}{187}{388} & \sqcell{oakink}{contactpose_cup}{MP}{1177}{642} & \sqcell{oakink}{bottle27}{MP}{77}{388} \\[4pt]
\sqrow{LCD~\cite{yang2026convex}} & \sqcell{oakink}{fuji_instax_camera}{LCD}{208098}{694} & \sqcell{oakink}{contactpose_utah_teapot}{LCD}{127617}{808} & \sqcell{oakink}{contactpose_gamecontroller}{LCD}{14472}{808} & \sqcell{oakink}{mug_s005}{LCD}{41475}{672} & \sqcell{oakink}{mug_s014}{LCD}{79242}{808} & \sqcell{oakink}{mug_s002}{LCD}{73827}{809} & \sqcell{oakink}{stanley_pincer_large}{LCD}{65376}{388} & \sqcell{oakink}{mug_s013}{LCD}{82563}{808} & \sqcell{oakink}{mug_s024}{LCD}{92850}{808} & \sqcell{oakink}{mug_s018}{LCD}{151335}{808} & \sqcell{oakink}{037_scissors}{LCD}{16269}{388} & \sqcell{oakink}{contactpose_cup}{LCD}{47427}{642} & \sqcell{oakink}{bottle27}{LCD}{84429}{388} \\[4pt]
\sqrow{CoACD~\cite{wei2022coacd}} & \sqcell{oakink}{fuji_instax_camera}{CoACD}{211590}{694} & \sqcell{oakink}{contactpose_utah_teapot}{CoACD}{78999}{808} & \sqcell{oakink}{contactpose_gamecontroller}{CoACD}{15642}{808} & \sqcell{oakink}{mug_s005}{CoACD}{43299}{672} & \sqcell{oakink}{mug_s014}{CoACD}{59604}{808} & \sqcell{oakink}{mug_s002}{CoACD}{57429}{809} & \sqcell{oakink}{stanley_pincer_large}{CoACD}{61173}{388} & \sqcell{oakink}{mug_s013}{CoACD}{69417}{808} & \sqcell{oakink}{mug_s024}{CoACD}{56760}{808} & \sqcell{oakink}{mug_s018}{CoACD}{108183}{808} & \sqcell{oakink}{037_scissors}{CoACD}{9138}{388} & \sqcell{oakink}{contactpose_cup}{CoACD}{19323}{642} & \sqcell{oakink}{bottle27}{CoACD}{75570}{388} \\[4pt]
\sqrow{\begin{tabular}{@{}c@{}}\dash\\(Ours)\end{tabular}} & \sqcell{oakink}{fuji_instax_camera}{DASH}{729}{694} & \sqcell{oakink}{contactpose_utah_teapot}{DASH}{727}{808} & \sqcell{oakink}{contactpose_gamecontroller}{DASH}{722}{808} & \sqcell{oakink}{mug_s005}{DASH}{713}{672} & \sqcell{oakink}{mug_s014}{DASH}{689}{808} & \sqcell{oakink}{mug_s002}{DASH}{666}{809} & \sqcell{oakink}{stanley_pincer_large}{DASH}{631}{388} & \sqcell{oakink}{mug_s013}{DASH}{621}{808} & \sqcell{oakink}{mug_s024}{DASH}{619}{808} & \sqcell{oakink}{mug_s018}{DASH}{612}{808} & \sqcell{oakink}{037_scissors}{DASH}{608}{388} & \sqcell{oakink}{contactpose_cup}{DASH}{603}{642} & \sqcell{oakink}{bottle27}{DASH}{574}{388} \\[4pt]
\sqrow{GT} & \sqgt{oakink}{fuji_instax_camera}{694} & \sqgt{oakink}{contactpose_utah_teapot}{808} & \sqgt{oakink}{contactpose_gamecontroller}{808} & \sqgt{oakink}{mug_s005}{672} & \sqgt{oakink}{mug_s014}{808} & \sqgt{oakink}{mug_s002}{809} & \sqgt{oakink}{stanley_pincer_large}{388} & \sqgt{oakink}{mug_s013}{808} & \sqgt{oakink}{mug_s024}{808} & \sqgt{oakink}{mug_s018}{808} & \sqgt{oakink}{037_scissors}{388} & \sqgt{oakink}{contactpose_cup}{642} & \sqgt{oakink}{bottle27}{388} \\
\end{tabular}
\caption{Additional qualitative comparison on OakInk~\cite{oakink}. The number below each result is the number of parameters.}
\label{fig:supp_qual_oakink}
\end{figure*}

\begin{figure*}[t]
\centering
\setlength{\tabcolsep}{0pt}
\renewcommand{\arraystretch}{1}
\setlength{\sqh}{\dimexpr(\linewidth-\sqlab)*800/10554\relax}
\begin{tabular}{@{}ccccccccccccccc@{}}
\sqrow{SuperFit~\cite{superfit}} & \sqcell{oakink2}{oak2_O02_0015_00010}{SuperFit}{194}{808} & \sqcell{oakink2}{oak2_O02_0049_00001}{SuperFit}{149}{808} & \sqcell{oakink2}{oak2_O02_0094_00001}{SuperFit}{74}{807} & \sqcell{oakink2}{oak2_O02_0013_00005}{SuperFit}{329}{736} & \sqcell{oakink2}{oak2_O02_0015_00002}{SuperFit}{254}{632} & \sqcell{oakink2}{oak2_O02_0015_00014}{SuperFit}{194}{540} & \sqcell{oakink2}{oak2_O02_0013_00004}{SuperFit}{269}{808} & \sqcell{oakink2}{oak2_O02_0045_00002}{SuperFit}{404}{808} & \sqcell{oakink2}{oak2_O02_0015_00025}{SuperFit}{239}{808} & \sqcell{oakink2}{oak2_O02_0015_00017}{SuperFit}{239}{567} & \sqcell{oakink2}{oak2_S10001}{SuperFit}{104}{808} & \sqcell{oakink2}{oak2_O02_0003_00004}{SuperFit}{209}{807} & \sqcell{oakink2}{oak2_O02_0015_00004}{SuperFit}{119}{809} & \sqcell{oakink2}{oak2_C12001}{SuperFit}{74}{808} \\[4pt]
\sqrow{MP~\cite{liu2023marching}} & \sqcell{oakink2}{oak2_O02_0015_00010}{MP}{836}{808} & \sqcell{oakink2}{oak2_O02_0049_00001}{MP}{341}{808} & \sqcell{oakink2}{oak2_O02_0094_00001}{MP}{154}{807} & \sqcell{oakink2}{oak2_O02_0013_00005}{MP}{1089}{736} & \sqcell{oakink2}{oak2_O02_0015_00002}{MP}{396}{632} & \sqcell{oakink2}{oak2_O02_0015_00014}{MP}{1199}{540} & \sqcell{oakink2}{oak2_O02_0013_00004}{MP}{1892}{808} & \sqcell{oakink2}{oak2_O02_0045_00002}{MP}{3047}{808} & \sqcell{oakink2}{oak2_O02_0015_00025}{MP}{1089}{808} & \sqcell{oakink2}{oak2_O02_0015_00017}{MP}{1232}{567} & \sqcell{oakink2}{oak2_S10001}{MP}{1430}{808} & \sqcell{oakink2}{oak2_O02_0003_00004}{MP}{539}{807} & \sqcell{oakink2}{oak2_O02_0015_00004}{MP}{693}{809} & \sqcell{oakink2}{oak2_C12001}{MP}{825}{808} \\[4pt]
\sqrow{LCD~\cite{yang2026convex}} & \sqcell{oakink2}{oak2_O02_0015_00010}{LCD}{13251}{808} & \sqcell{oakink2}{oak2_O02_0049_00001}{LCD}{18663}{808} & \sqcell{oakink2}{oak2_O02_0094_00001}{LCD}{6009}{807} & \sqcell{oakink2}{oak2_O02_0013_00005}{LCD}{34467}{736} & \sqcell{oakink2}{oak2_O02_0015_00002}{LCD}{31896}{632} & \sqcell{oakink2}{oak2_O02_0015_00014}{LCD}{29982}{540} & \sqcell{oakink2}{oak2_O02_0013_00004}{LCD}{24522}{808} & \sqcell{oakink2}{oak2_O02_0045_00002}{LCD}{32028}{808} & \sqcell{oakink2}{oak2_O02_0015_00025}{LCD}{15951}{808} & \sqcell{oakink2}{oak2_O02_0015_00017}{LCD}{27213}{567} & \sqcell{oakink2}{oak2_S10001}{LCD}{21666}{808} & \sqcell{oakink2}{oak2_O02_0003_00004}{LCD}{17085}{807} & \sqcell{oakink2}{oak2_O02_0015_00004}{LCD}{22467}{809} & \sqcell{oakink2}{oak2_C12001}{LCD}{40944}{808} \\[4pt]
\sqrow{CoACD~\cite{wei2022coacd}} & \sqcell{oakink2}{oak2_O02_0015_00010}{CoACD}{6105}{808} & \sqcell{oakink2}{oak2_O02_0049_00001}{CoACD}{4584}{808} & \sqcell{oakink2}{oak2_O02_0094_00001}{CoACD}{2823}{807} & \sqcell{oakink2}{oak2_O02_0013_00005}{CoACD}{17289}{736} & \sqcell{oakink2}{oak2_O02_0015_00002}{CoACD}{12144}{632} & \sqcell{oakink2}{oak2_O02_0015_00014}{CoACD}{10899}{540} & \sqcell{oakink2}{oak2_O02_0013_00004}{CoACD}{13908}{808} & \sqcell{oakink2}{oak2_O02_0045_00002}{CoACD}{13965}{808} & \sqcell{oakink2}{oak2_O02_0015_00025}{CoACD}{6909}{808} & \sqcell{oakink2}{oak2_O02_0015_00017}{CoACD}{10257}{567} & \sqcell{oakink2}{oak2_S10001}{CoACD}{9264}{808} & \sqcell{oakink2}{oak2_O02_0003_00004}{CoACD}{5817}{807} & \sqcell{oakink2}{oak2_O02_0015_00004}{CoACD}{4302}{809} & \sqcell{oakink2}{oak2_C12001}{CoACD}{10101}{808} \\[4pt]
\sqrow{\begin{tabular}{@{}c@{}}\dash\\(Ours)\end{tabular}} & \sqcell{oakink2}{oak2_O02_0015_00010}{DASH}{652}{808} & \sqcell{oakink2}{oak2_O02_0049_00001}{DASH}{248}{808} & \sqcell{oakink2}{oak2_O02_0094_00001}{DASH}{183}{807} & \sqcell{oakink2}{oak2_O02_0013_00005}{DASH}{1893}{736} & \sqcell{oakink2}{oak2_O02_0015_00002}{DASH}{1467}{632} & \sqcell{oakink2}{oak2_O02_0015_00014}{DASH}{1406}{540} & \sqcell{oakink2}{oak2_O02_0013_00004}{DASH}{1210}{808} & \sqcell{oakink2}{oak2_O02_0045_00002}{DASH}{1191}{808} & \sqcell{oakink2}{oak2_O02_0015_00025}{DASH}{1190}{808} & \sqcell{oakink2}{oak2_O02_0015_00017}{DASH}{1134}{567} & \sqcell{oakink2}{oak2_S10001}{DASH}{994}{808} & \sqcell{oakink2}{oak2_O02_0003_00004}{DASH}{940}{807} & \sqcell{oakink2}{oak2_O02_0015_00004}{DASH}{925}{809} & \sqcell{oakink2}{oak2_C12001}{DASH}{904}{808} \\[4pt]
\sqrow{GT} & \sqgt{oakink2}{oak2_O02_0015_00010}{808} & \sqgt{oakink2}{oak2_O02_0049_00001}{808} & \sqgt{oakink2}{oak2_O02_0094_00001}{807} & \sqgt{oakink2}{oak2_O02_0013_00005}{736} & \sqgt{oakink2}{oak2_O02_0015_00002}{632} & \sqgt{oakink2}{oak2_O02_0015_00014}{540} & \sqgt{oakink2}{oak2_O02_0013_00004}{808} & \sqgt{oakink2}{oak2_O02_0045_00002}{808} & \sqgt{oakink2}{oak2_O02_0015_00025}{808} & \sqgt{oakink2}{oak2_O02_0015_00017}{567} & \sqgt{oakink2}{oak2_S10001}{808} & \sqgt{oakink2}{oak2_O02_0003_00004}{807} & \sqgt{oakink2}{oak2_O02_0015_00004}{809} & \sqgt{oakink2}{oak2_C12001}{808} \\
\end{tabular}
\\[4pt]
\setlength{\sqh}{\dimexpr(\linewidth-\sqlab)*800/8341\relax}
\begin{tabular}{@{}ccccccccccccccc@{}}
\sqrow{SuperFit~\cite{superfit}} & \sqcell{oakink2}{oak2_O02_0015_00020}{SuperFit}{149}{639} & \sqcell{oakink2}{oak2_O02_0015_00011}{SuperFit}{164}{380} & \sqcell{oakink2}{oak2_S10021}{SuperFit}{89}{674} & \sqcell{oakink2}{oak2_O02_0015_00013}{SuperFit}{254}{808} & \sqcell{oakink2}{oak2_O02_0026_00001}{SuperFit}{209}{752} & \sqcell{oakink2}{oak2_O02_0011_00003}{SuperFit}{209}{576} & \sqcell{oakink2}{oak2_O02_0011_00002}{SuperFit}{224}{444} & \sqcell{oakink2}{oak2_O02_0015_00016}{SuperFit}{149}{808} & \sqcell{oakink2}{oak2_O02_0029_00009}{SuperFit}{164}{438} & \sqcell{oakink2}{oak2_O02_0015_00022}{SuperFit}{224}{808} & \sqcell{oakink2}{oak2_O02_0204_00001}{SuperFit}{224}{367} & \sqcell{oakink2}{oak2_O02_0010_00003}{SuperFit}{194}{648} & \sqcell{oakink2}{oak2_O02_0029_00012}{SuperFit}{179}{446} & \sqcell{oakink2}{oak2_O02_0015_00008}{SuperFit}{269}{553} \\[4pt]
\sqrow{MP~\cite{liu2023marching}} & \sqcell{oakink2}{oak2_O02_0015_00020}{MP}{1210}{639} & \sqcell{oakink2}{oak2_O02_0015_00011}{MP}{1331}{380} & \sqcell{oakink2}{oak2_S10021}{MP}{1881}{674} & \sqcell{oakink2}{oak2_O02_0015_00013}{MP}{891}{808} & \sqcell{oakink2}{oak2_O02_0026_00001}{MP}{44}{752} & \sqcell{oakink2}{oak2_O02_0011_00003}{MP}{2200}{576} & \sqcell{oakink2}{oak2_O02_0011_00002}{MP}{924}{444} & \sqcell{oakink2}{oak2_O02_0015_00016}{MP}{693}{808} & \sqcell{oakink2}{oak2_O02_0029_00009}{MP}{1089}{438} & \sqcell{oakink2}{oak2_O02_0015_00022}{MP}{737}{808} & \sqcell{oakink2}{oak2_O02_0204_00001}{MP}{418}{367} & \sqcell{oakink2}{oak2_O02_0010_00003}{MP}{1012}{648} & \sqcell{oakink2}{oak2_O02_0029_00012}{MP}{1221}{446} & \sqcell{oakink2}{oak2_O02_0015_00008}{MP}{1177}{553} \\[4pt]
\sqrow{LCD~\cite{yang2026convex}} & \sqcell{oakink2}{oak2_O02_0015_00020}{LCD}{39987}{639} & \sqcell{oakink2}{oak2_O02_0015_00011}{LCD}{27339}{380} & \sqcell{oakink2}{oak2_S10021}{LCD}{23391}{674} & \sqcell{oakink2}{oak2_O02_0015_00013}{LCD}{12222}{808} & \sqcell{oakink2}{oak2_O02_0026_00001}{LCD}{39303}{752} & \sqcell{oakink2}{oak2_O02_0011_00003}{LCD}{28182}{576} & \sqcell{oakink2}{oak2_O02_0011_00002}{LCD}{28683}{444} & \sqcell{oakink2}{oak2_O02_0015_00016}{LCD}{18405}{808} & \sqcell{oakink2}{oak2_O02_0029_00009}{LCD}{16542}{438} & \sqcell{oakink2}{oak2_O02_0015_00022}{LCD}{10071}{808} & \sqcell{oakink2}{oak2_O02_0204_00001}{LCD}{21870}{367} & \sqcell{oakink2}{oak2_O02_0010_00003}{LCD}{29919}{648} & \sqcell{oakink2}{oak2_O02_0029_00012}{LCD}{17742}{446} & \sqcell{oakink2}{oak2_O02_0015_00008}{LCD}{25932}{553} \\[4pt]
\sqrow{CoACD~\cite{wei2022coacd}} & \sqcell{oakink2}{oak2_O02_0015_00020}{CoACD}{12741}{639} & \sqcell{oakink2}{oak2_O02_0015_00011}{CoACD}{10263}{380} & \sqcell{oakink2}{oak2_S10021}{CoACD}{9486}{674} & \sqcell{oakink2}{oak2_O02_0015_00013}{CoACD}{4845}{808} & \sqcell{oakink2}{oak2_O02_0026_00001}{CoACD}{11115}{752} & \sqcell{oakink2}{oak2_O02_0011_00003}{CoACD}{10833}{576} & \sqcell{oakink2}{oak2_O02_0011_00002}{CoACD}{9522}{444} & \sqcell{oakink2}{oak2_O02_0015_00016}{CoACD}{4584}{808} & \sqcell{oakink2}{oak2_O02_0029_00009}{CoACD}{4206}{438} & \sqcell{oakink2}{oak2_O02_0015_00022}{CoACD}{4614}{808} & \sqcell{oakink2}{oak2_O02_0204_00001}{CoACD}{7326}{367} & \sqcell{oakink2}{oak2_O02_0010_00003}{CoACD}{7944}{648} & \sqcell{oakink2}{oak2_O02_0029_00012}{CoACD}{3942}{446} & \sqcell{oakink2}{oak2_O02_0015_00008}{CoACD}{10461}{553} \\[4pt]
\sqrow{\begin{tabular}{@{}c@{}}\dash\\(Ours)\end{tabular}} & \sqcell{oakink2}{oak2_O02_0015_00020}{DASH}{840}{639} & \sqcell{oakink2}{oak2_O02_0015_00011}{DASH}{818}{380} & \sqcell{oakink2}{oak2_S10021}{DASH}{804}{674} & \sqcell{oakink2}{oak2_O02_0015_00013}{DASH}{799}{808} & \sqcell{oakink2}{oak2_O02_0026_00001}{DASH}{787}{752} & \sqcell{oakink2}{oak2_O02_0011_00003}{DASH}{783}{576} & \sqcell{oakink2}{oak2_O02_0011_00002}{DASH}{736}{444} & \sqcell{oakink2}{oak2_O02_0015_00016}{DASH}{715}{808} & \sqcell{oakink2}{oak2_O02_0029_00009}{DASH}{713}{438} & \sqcell{oakink2}{oak2_O02_0015_00022}{DASH}{702}{808} & \sqcell{oakink2}{oak2_O02_0204_00001}{DASH}{692}{367} & \sqcell{oakink2}{oak2_O02_0010_00003}{DASH}{686}{648} & \sqcell{oakink2}{oak2_O02_0029_00012}{DASH}{682}{446} & \sqcell{oakink2}{oak2_O02_0015_00008}{DASH}{666}{553} \\[4pt]
\sqrow{GT} & \sqgt{oakink2}{oak2_O02_0015_00020}{639} & \sqgt{oakink2}{oak2_O02_0015_00011}{380} & \sqgt{oakink2}{oak2_S10021}{674} & \sqgt{oakink2}{oak2_O02_0015_00013}{808} & \sqgt{oakink2}{oak2_O02_0026_00001}{752} & \sqgt{oakink2}{oak2_O02_0011_00003}{576} & \sqgt{oakink2}{oak2_O02_0011_00002}{444} & \sqgt{oakink2}{oak2_O02_0015_00016}{808} & \sqgt{oakink2}{oak2_O02_0029_00009}{438} & \sqgt{oakink2}{oak2_O02_0015_00022}{808} & \sqgt{oakink2}{oak2_O02_0204_00001}{367} & \sqgt{oakink2}{oak2_O02_0010_00003}{648} & \sqgt{oakink2}{oak2_O02_0029_00012}{446} & \sqgt{oakink2}{oak2_O02_0015_00008}{553} \\
\end{tabular}
\caption{Additional qualitative comparison on OakInk2~\cite{oakink2}. The number below each result is the number of parameters.}
\label{fig:supp_qual_oakink2}
\end{figure*}

\end{document}